\documentclass[letterpaper]{article}
\usepackage{aaai2027}
\usepackage[hyphens]{url}
\usepackage{graphicx}
\usepackage{natbib}
\usepackage{caption}
\usepackage{amsmath}
\usepackage{amssymb}
\usepackage{booktabs}
\usepackage{array}
\usepackage{multirow}
\usepackage{algorithm}
\usepackage[noend]{algpseudocode}
\algrenewcommand\algorithmicindent{1.0em}

\newcommand{\method}{S-GAP}
\newcommand{\nm}{\ensuremath{N\mathord{:}M}}

\newcommand{\best}[1]{\textbf{#1}}
\newcommand{\runnerup}[1]{\underline{#1}}

\title{S-GAP: Saliency-Stratified Group Alignment via Permutations for Efficient LLM Prefill with \nm{} Activation Sparsity}
\author{
    Maosen Zhao\textsuperscript{\rm 1,2}\equalcontrib,
    Peng Ye\textsuperscript{\rm 3,4}\equalcontrib,
    Yaoxin Yang\textsuperscript{\rm 2}\equalcontrib,
    Pengtao Chen\textsuperscript{\rm 2},
    Jiaxin Wang\textsuperscript{\rm 1,5},
    Tao Chen\textsuperscript{\rm 1,2}\corresponding
}
\affiliations{
    \textsuperscript{\rm 1}Shanghai Innovation Institute\\
    \textsuperscript{\rm 2}College of Future Information Technology, Fudan University\\
    \textsuperscript{\rm 3}Shanghai Artificial Intelligence Laboratory\\
    \textsuperscript{\rm 4}The Chinese University of Hong Kong\\
    \textsuperscript{\rm 5}College of Software, Xi'an Jiaotong University\\
    260108090050@sii.edu.cn, eetchen@fudan.edu.cn
}

\begin{document}
\maketitle

\begin{abstract}
Long-context and batched large language model (LLM) inference increasingly
shifts computation toward prefill. Dynamic activation sparsity can reduce its
projection-dominated cost, but unstructured masks cannot readily exploit
efficient kernels that require regular \nm{} structure. Fixed groups impose
independent local budgets: when salient channels concentrate in one group,
limited slots force some to be dropped. We define this mismatch between
saliency concentration and local capacity as an \emph{\nm{} saliency collision}
and introduce the Forced-Drop Rate (FDR) to quantify its severity. We propose Saliency-Stratified Group Alignment
via
Permutations (S-GAP), a post-training framework for \nm{} activation sparsity
in LLM prefill. S-GAP uses saliency stratification and absorbable channel
permutations to reorganize local competition, followed by token-dependent,
saliency-aware selection within each group. This design narrows the quality gap
while preserving regular execution. For attention, Factorized Head--Group
Alignment (HGA) constructs a deployable $o_{\mathrm{proj}}$ input layout under
query-head and KV-sharing-group topology. QKV-Coupled Saliency Scoring (QCS)
couples multi-consumer saliency at the shared QKV input with downstream
sensitivity at the $o_{\mathrm{proj}}$ input, mitigating the Q-dominance induced
by asymmetric Q/K/V output dimensions in grouped-query attention. We further
extend CUTLASS's native 2:4 sparse GEMM path with dynamic selection
and packing for token-dependent activation masks.
Across three dense models, one MoE model, and three \nm{} formats, S-GAP ranks
first among sparse methods in all 24 main-table accuracy settings and all 12
perplexity settings, while remaining competitive on GSM8K and LongBench. Under
2:4 activation sparsity, S-GAP delivers up to $1.58\times$ prefill
speedup for Qwen2.5-7B-Instruct on an RTX 4090.
\end{abstract}

\section{Introduction}

Long-context and batched LLM inference increasingly concentrates computation in prefill~\citep{agrawal2024taming,zhong2024distserve}, whose projection-heavy workloads are highly parallel but demand regular execution. Dynamic activation sparsity reduces this cost while adapting to each token. Yet existing methods largely rely on irregular unstructured masks developed for autoregressive decoding~\citep{liu2025training,liu2025rosa,chen2026wisparse}, whereas efficient prefill kernels require regular sparsity such as \nm{}~\citep{mishra2021accelerating,an2025amber}.

\begin{figure}[!t]
\centering
\includegraphics[width=\columnwidth]{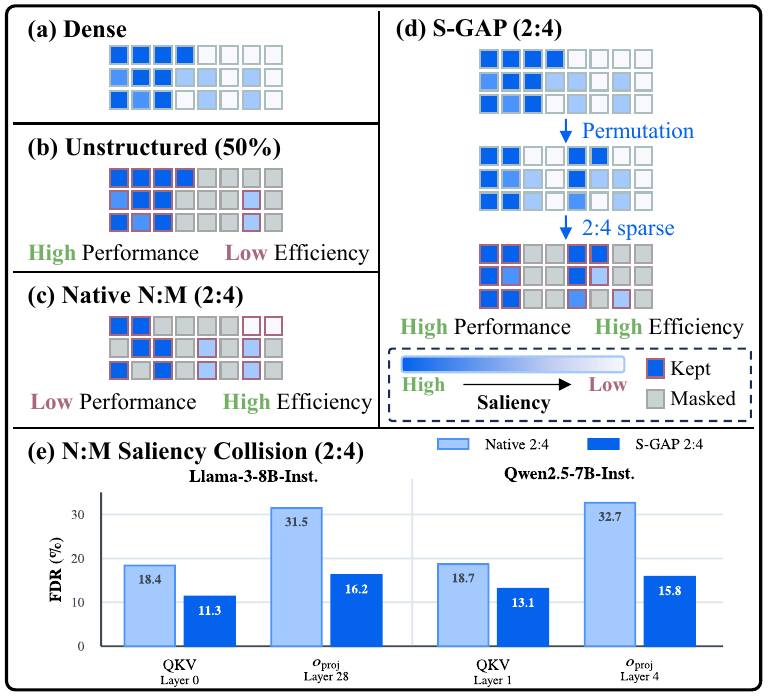}
\caption{\nm{} saliency collisions and their mitigation by S-GAP. Top:
conceptual comparison of channel retention under dense, unstructured, native
2:4, and S-GAP 2:4 execution. Bottom: measured FDR ($\downarrow$) at
representative QKV and $o_{\mathrm{proj}}$ sites in Llama-3-8B-Instruct and
Qwen2.5-7B-Instruct.}
\label{fig:problem}
\end{figure}

This regularity comes at a cost: at the same sparsity ratio, the quality gap
between \nm{} and unstructured activation sparsity depends not only on
whether each token retains the right channels, but also on which channels are
assigned to compete within each local group. Existing methods commonly use
weight-aware scores to rank activation channels by their estimated downstream
importance~\citep{chen2026wisparse,an2025amber}. Such scores improve channel selection without changing the fixed
competition among channels. Under a global budget,
unstructured sparsity can retain the most salient channels for each token and
thus provides a natural quality reference. In contrast, \nm{} sparsity
assigns exactly $N$ retention slots to every fixed group of $M$ channels. When
more than $N$ salient channels co-occur in one group, its limited local budget
forces some of them to be dropped, while other groups may retain less salient
channels simply to satisfy their fixed quotas. We call this forced loss of
salient channels, caused by the mismatch between saliency concentration and
local capacity, an \emph{\nm{} saliency collision}. We quantify it using
the Forced-Drop Rate (FDR), the fraction of matched-unstructured selections
that local \nm{} capacity forces to be dropped. As shown in
Figure~\ref{fig:problem}, native \nm{} grouping
induces substantial forced dropping across projection sites, indicating that
saliency collisions are a systematic structural bias rather than isolated
cases. This observation raises our central question: can we reorganize local
channel competition to better align fixed groups with channel saliency while
preserving regular \nm{} execution?

Unlike \nm{} weight permutations that optimize a fixed sparse
mask~\citep{li2023sparse,zou2026permllm}, activation sparsity requires a static,
absorbable layout that supports token-dependent masks across multiple
downstream consumers.
To address this challenge, we introduce Saliency-Stratified Group Alignment
via Permutations (S-GAP), a post-training framework for accurate and regular
\nm{} activation sparsity during LLM prefill. S-GAP uses channel saliency
to determine not only which channels each token retains, but also which
channels share a local retention budget. Using calibration data, it estimates
channel saliency, ranks the channels, and partitions the ranking into strata.
It then constructs each fixed \nm{} group by interleaving channels from
different strata, preventing high-saliency channels from clustering under the
same local budget. During inference, saliency also guides token-wise top-$N$
selection within each group, aligning the static grouping with dynamic channel
retention. At linear sites where the computation graph permits, the resulting
permutations are folded into adjacent linear maps without changing the dense
function, translating global saliency structure into regular, contiguous \nm{}
layouts suitable for efficient execution.

Attention, however, permits only constrained deployable permutations. At the
$o_{\mathrm{proj}}$ input, an arbitrary full-width channel reordering cannot be
absorbed into standard head-major attention: folding it into Q/K/V projections
alters within-head attention interactions, whereas applying it explicitly
requires an irregular runtime relayout. Factorized Head--Group Alignment (HGA)
therefore preserves within-head channel order, groups matching channel
coordinates across query heads and KV-sharing groups (sets of query heads
sharing one key/value head) in a regular pattern, and orders complete query
heads by saliency. Each local \nm{} group thus contains matched coordinates
from head streams with greater saliency separation. The shared QKV input presents a
different challenge. In grouped-query attention (GQA)~\citep{ainslie2023gqa}, Q has a
larger output dimension than K/V, causing conventional multi-consumer
aggregation to be dominated by Q and obscuring an input channel's joint effects
on attention routing and value aggregation. QKV-Coupled Saliency Scoring (QCS)
scores each shared-input channel by its downstream effect on the
$o_{\mathrm{proj}}$ input and mixes this score adaptively, layer by layer, with
the raw saliency score. HGA and QCS respectively
address the attention-specific layout constraint and scoring bias, yielding
more effective local competition and higher attention-output fidelity while
preserving attention semantics and regular \nm{} execution.

Our contributions are threefold:
\begin{itemize}
    \item We define \emph{saliency collision} as the structural mismatch in
    which local \nm{} budgets force high-saliency channels to be dropped, and
    introduce FDR to quantify the deviation from matched-sparsity unstructured
    selection.

    \item We propose S-GAP, which reorganizes fixed \nm{} groups through
    absorbable saliency-stratified permutations and applies the same saliency
    principle to token-dependent within-group top-$N$ selection. For attention,
    HGA expands the admissible grouping freedom at the $o_{\mathrm{proj}}$
    input while preserving within-head channel order; QCS adaptively combines
    the raw saliency score with a sensitivity score measuring each channel's
    effect on the $o_{\mathrm{proj}}$ input.

    \item We extend the native 2:4 sparse GEMM path in
    CUTLASS~\citep{nvidia2026cutlass} to token-dependent activation masks.
    Across three dense models, one MoE model, and three \nm{} formats, S-GAP
    outperforms all other sparse methods in all 24 accuracy and all 12
    perplexity settings, while achieving $1.42$--$1.58\times$ prefill speedup
    on an RTX 4090.
\end{itemize}

\section{Related Work}

\subsection{Dynamic Activation Sparsity for LLM Inference}

Dynamic activation sparsity adapts computation to each input through contextual
subnetwork prediction, dynamic thresholding, sparsity-inducing activations or
training, and post-training token-wise pruning~\citep{liu2023deja,song2023powerinfer,lee2024cats,mirzadeh2024relu,song2024prosparse,wang2024q,liu2025training,liu2025rosa,chen2026wisparse}.
Most methods target autoregressive decoding and use thresholded or global
top-$K$ irregular masks. Their flexible selection under a global budget provides
a natural matched-sparsity quality reference, but does not directly support the
regular sparse execution required for parallel prefill. Prefill therefore calls
for structured sparsity that preserves token-wise adaptivity.

\begin{figure*}[t]
\centering
\includegraphics[width=\textwidth]{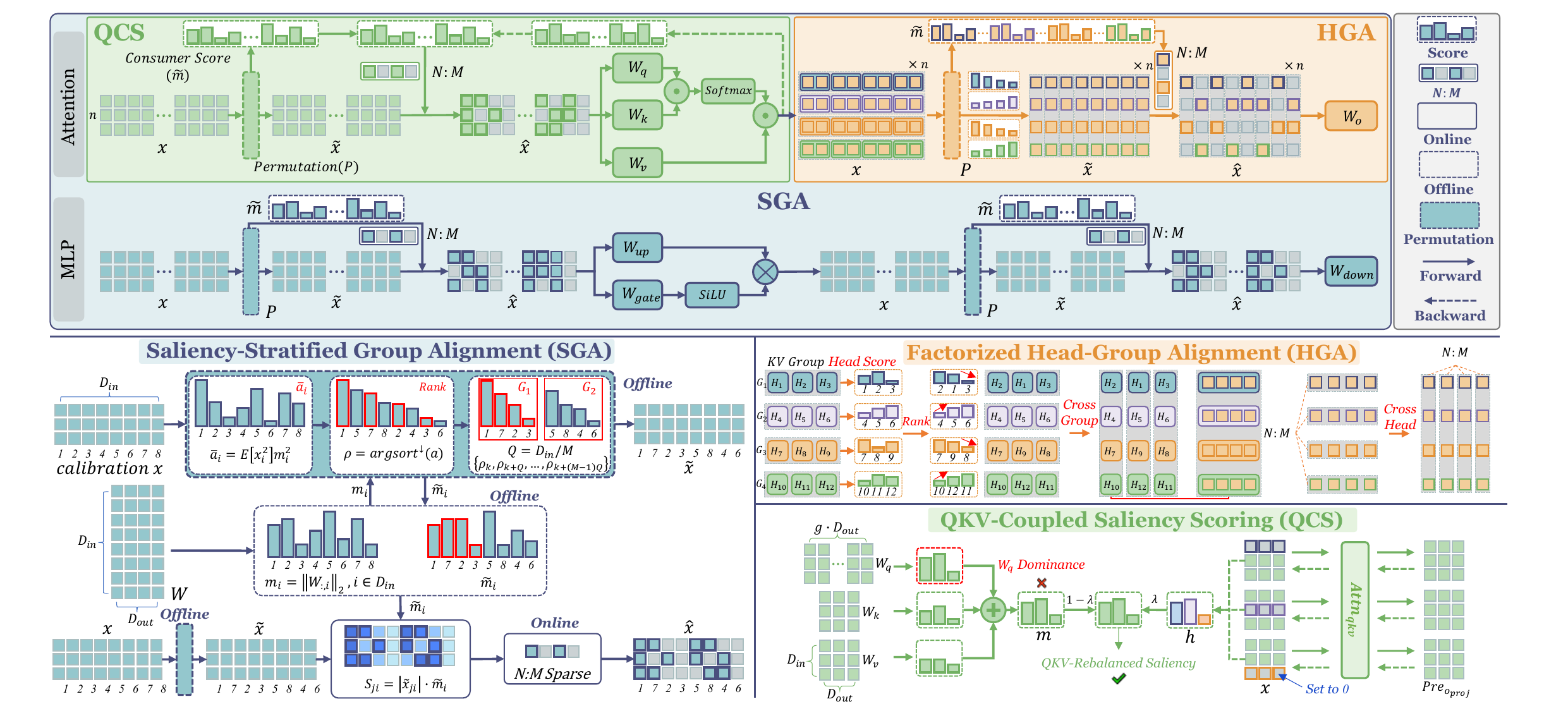}
\caption{S-GAP overview. SGA is the backbone: fixed
saliency-stratified permutations define local competitors offline, and
saliency-aware \nm{} selection remains token-dependent online. HGA realizes a
deployable $o_{\mathrm{proj}}$ input layout under head/KV topology, while QCS
adapts the raw saliency score using downstream attention sensitivity. Fixed
permutations are absorbed into adjacent projections or the target attention
write layout; dashed reverse arrows denote calibration-only vector--Jacobian
products.}
\label{fig:sgap-overview}
\end{figure*}

\subsection{\nm{} Activation Sparsity for Efficient Prefill}

Modern sparse hardware accelerates regular \nm{} operands, notably NVIDIA's
2:4 Sparse Tensor Cores~\citep{mishra2021accelerating}. Existing \nm{} research
has focused primarily on static weight sparsity:
SparseGPT and Wanda construct fixed masks~\citep{frantar2023sparsegpt,sun2024simple},
while E-Sparse and PermLLM further optimize their grouping through channel
permutations~\citep{li2023sparse,zou2026permllm}. Dynamic activation sparsity
imposes different requirements: one static, absorbable layout must support both
token-dependent masks and multiple consumers of the same input. Amber-Pruner
combines robust activation scoring with sensitivity-aware dense preservation for
prefill~\citep{an2025amber}, but retains predefined groups and focuses on channel
selection and sparsity allocation. In contrast, we treat group construction as
a core design variable while preserving token-wise adaptivity and respecting
attention's structural constraints.

\section{Method}

Figure~\ref{fig:sgap-overview} summarizes S-GAP, a post-training framework for
efficient \nm{}-activation-sparse LLM prefill. We first use the Forced-Drop Rate
(FDR) to quantify saliency collisions against a matched-sparsity unstructured
reference. Saliency-Stratified Group Alignment (SGA) aligns fixed groups
with channel saliency through absorbable permutations and token-adaptive
selection. For attention, Factorized Head--Group Alignment (HGA) constructs a
deployable $o_{\mathrm{proj}}$-input layout, while QKV-Coupled Saliency Scoring
(QCS) combines raw and downstream-coupled saliency scores. A CUTLASS-based
dynamic 2:4 prefill kernel executes these masks.

\subsection{Characterizing \nm{} Saliency Collisions}

Existing dynamic activation-sparsity methods are typically designed for
autoregressive decoding and operate under unstructured global budgets, allowing
each newly generated token to retain its most salient channels~\citep{liu2025training,liu2025rosa,chen2026wisparse}.
At matched sparsity, this unrestricted selection provides a natural quality
reference. Yet its irregular token-wise masks do not map naturally to the
regular sparse kernels needed for efficient parallel prefill.

We therefore consider \nm{} activation sparsity, which retains exactly $N$
channels in each fixed $M$-channel group. For token activation
$x_t\in\mathbb{R}^{D}$ and a fixed partition
$\mathcal{G}=\{G_k\}_{k=1}^{D/M}$, a valid mask $b_t\in\{0,1\}^{D}$ satisfies
$\sum_{i\in G_k}b_{t,i}=N$ and yields $\widetilde{x}_t=b_t\odot x_t$. The
partition $\mathcal{G}$ is static, whereas $b_t$ remains token-dependent. Thus,
\nm{} sparsity determines both which channels are retained and which channels
compete for each local budget. When several salient channels share a group, they
compete for only $N$ slots while less salient groups receive the same quota. We
term this structural mismatch an \emph{\nm{} saliency collision}.

To quantify the collision at the mask level, we construct a binary unstructured
reference mask $u_{t,i}\in\{0,1\}$ with the same sparsity and channel scoring rule. Let
$K_{t,k}=\sum_{i\in G_k}u_{t,i}$ denote the number of reference selections in
group $G_k$. Whenever $K_{t,k}>N$, the excess selections cannot be preserved by
any legal \nm{} mask. We therefore define the \nm{} Forced-Drop Rate (FDR) as
\begin{equation}
 \operatorname{FDR}_{\nm{}}=
 \frac{\sum_{t,k}\max(K_{t,k}-N,0)}
       {\sum_{t,k}K_{t,k}} .
 \label{eq:fdr}
\end{equation}
FDR is the fraction of reference selections forced to be dropped by local group
capacity, aggregated over calibration tokens and groups; lower is better.

FDR captures the structural loss induced by local capacity, but cannot fully
distinguish the functional impact of individual drops. We therefore also report
immediate-consumer NMSE: sparse--dense squared output
error normalized by dense output energy. Together, FDR and NMSE characterize
the \nm{}--unstructured gap from the complementary perspectives of structural
constraints and output distortion. We aim to reduce both while preserving
regular prefill execution.

\subsection{Saliency-Stratified Group Alignment (SGA)}
\label{sec:sga}

Table~\ref{tab:gap-collision} reveals a substantial gap between native \nm{}
grouping and its unstructured reference. The fact that random
permutations can alleviate this gap in some cases shows that which channels
share each local budget is itself an important design variable. However, the
gain depends on how channels are rearranged, motivating a saliency-guided
rather than arbitrary permutation.

\begin{table}[t]
\centering
\setlength{\tabcolsep}{3.2pt}
\begin{tabular}{@{}lcc@{}}
\toprule
Grouping & Llama-3-8B-Inst & Qwen2.5-7B-Inst \\
\cmidrule(lr){2-3}
& QKV & Down \\
\midrule
Native & 18.39 / $3.32{\times}10^{-4}$ & 18.67 / $1.33{\times}10^{-3}$ \\
Random & 18.37 / $3.65{\times}10^{-4}$ & 18.81 / $1.37{\times}10^{-3}$ \\
SGA & \best{11.29} / $\boldsymbol{3.90{\times}10^{-5}}$ &
\best{14.86} / $\boldsymbol{9.27{\times}10^{-4}}$ \\
\midrule
& Llama-3-8B-Inst & Qwen2.5-7B-Inst \\
\cmidrule(lr){2-3}
& $o_{\mathrm{proj}}$ & $o_{\mathrm{proj}}$ \\
\midrule
Native & 29.79 / .03461 & 24.63 / .04905 \\
Random & 30.07 / .03403 & 24.41 / .04762 \\
SGA & \best{28.77 / .03311} & \best{23.11 / .04442} \\
\bottomrule
\end{tabular}
\caption{Unstructured-to-2:4 compatibility. Entries report FDR (\%) /
immediate-consumer NMSE; lower is better for both metrics. All layouts use
the same channel score and 2:4 budget.}
\label{tab:gap-collision}
\end{table}

\noindent\textbf{Unified Per-Channel Saliency.}
For channel $i$ at layer $l$, we estimate its calibration energy
$e_{l,i}=\mathbb{E}_{t}[x_{l,t,i}^{2}]$ and aggregate the corresponding
input-column norms across all consuming projections $c$ as
$m_{l,i}=\big(\sum_c\lVert W^{(c)}_{l,:,i}\rVert_2^2\big)^{1/2}$. Their unified
saliency is
\begin{equation}
 a_{l,i}=e_{l,i}m_{l,i}^{2}.
 \label{eq:gap-saliency}
\end{equation}
This estimates the aggregate squared output change caused by removing channel
$i$. The weight-aware form follows established activation-sparsity scoring
practice~\citep{chen2026wisparse,an2025amber} and drives both offline grouping and
online selection.

\noindent\textbf{Saliency-Stratified Permutation.} Let $\rho_l(r)$ be the
channel index at rank $r$ under descending $a_{l,i}$ and set $Q=D/M$. S-GAP
splits this ranking into $M$ equal strata. For group $k$ and within-group slot
$j$, the fixed permutation is
\begin{equation}
 \pi_l(kM+j)=\rho_l(k+jQ),\quad
 k\in[0,Q),\;j\in[0,M).
 \label{eq:gap-strata}
\end{equation}
Each contiguous group therefore draws one channel from every saliency stratum,
changing the competitors without relaxing the local budget. The construction
adapts directly to any group width $M$.

\noindent\textbf{Saliency-Aware \nm{} Selection.}
Permutation determines the competitors; the winners remain token-dependent.
Within each permuted group $G_{l,k}$, S-GAP retains
\begin{equation}
 \Omega_{l,t,k}=\underset{i\in G_{l,k}}{\operatorname{TopN}}
 \left\{|x_{l,t,i}|m_{l,i}\right\}.
 \label{eq:gap-online}
\end{equation}
Here, $\operatorname{TopN}$ returns the $N$ largest-scoring indices. Selected
channels retain their values and the rest are zeroed. Thus,
$e_{l,i}m_{l,i}^{2}$ defines the offline groups, while $m_{l,i}$ weights the
token-wise competition; no global top-$K$ or value rescaling is required.

The permutation is compiled away before sparsification: for downstream weight
$W$ and permutation matrix $P_l$, setting $x'_t=P_lx_t$ and $W'=WP_l^\top$
preserves the dense mapping, $W'x'_t=Wx_t$. The sparse mask is therefore applied
to more favorable contiguous competitors without changing the dense function.

Table~\ref{tab:gap-collision} confirms that saliency-stratified grouping
narrows the \nm{}--unstructured gap across multiple projection sites, reducing
both FDR and immediate-consumer NMSE.

\subsection{Attention-Aware Group Alignment}
\label{sec:oproj-layout}
Generic group alignment treats channels as a flat sequence, but attention adds
two structural constraints: head/KV topology at the $o_{\mathrm{proj}}$ input
and coupled routing--value effects at the shared QKV input. We address them
with separate output-layout and input-saliency adaptations.

\noindent\textbf{Factorized Head--Group Alignment (HGA).}
At the $o_{\mathrm{proj}}$ input, GQA~\citep{ainslie2023gqa} restricts the admissible
permutation scope. Because query heads share a KV head, independent within-head
permutations cannot be folded into their shared $V$ projection. Together with
the head-major $o_{\mathrm{proj}}$ layout, the conservative design confines each
contiguous \nm{} group to one query head; we call this layout \emph{Head-local}.

Table~\ref{tab:gap-collision} shows that Head-local grouping yields smaller gains
at $o_{\mathrm{proj}}$ than at the other projection sites. To distinguish an
inadequate score from an overly restricted grouping scope, we extend the same
output-NMSE analysis to all layers of both models. Table~\ref{tab:oproj-scope}
first compares Head-local with two unrestricted diagnostics: a global random
permutation and Global SGA, which applies saliency-stratified grouping without
attention-topology constraints. Their substantially lower errors identify the
grouping scope, rather than saliency scoring alone, as the principal bottleneck.
These global layouts, however, require an irregular full-width relayout and are
not directly deployable. HGA therefore restores their useful head-level freedom
progressively under attention-compatible constraints.

\begin{table}[t]
\centering
\setlength{\tabcolsep}{3.2pt}
\begin{tabular}{@{}lcc@{}}
\toprule
Layout & Llama-3-8B-Inst & Qwen2.5-7B-Inst \\
\midrule
Head-local & 28.76 / .11624 & 27.81 / .09707 \\
Global random$^\dagger$ & 18.76 / .05570 & 18.76 / .04680 \\
Global SGA$^\dagger$ & \best{17.25} / .04984 & 17.71 / .04306 \\
\midrule
Cross-head & 22.68 / .06868 & 20.74 / .05198 \\
$+$ Cross-KV & 18.16 / .05038 & 17.63 / .04291 \\
$+$ Head order & 17.72 / \best{.04861} & \best{17.17 / .04145} \\
\bottomrule
\end{tabular}
\caption{$o_{\mathrm{proj}}$ layout scope. Entries report FDR (\%) /
output-NMSE. Global random and Global SGA ($\dagger$) are unrestricted,
non-deployable diagnostics; subsequent rows cumulatively add Cross-head,
Cross-KV, and Head order under attention-compatible constraints.}
\label{tab:oproj-scope}
\end{table}

HGA restores this freedom in three cumulative steps. We index an
$o_{\mathrm{proj}}$ input by $(k,h,d)$: a KV-sharing group, a query head within
that group, and a within-head coordinate. At a fixed coordinate $d$, Cross-head
groups corresponding channels from different query heads sharing one KV head.
Cross-KV preserves this coordinate alignment while admitting query heads from
different KV-sharing groups. For larger $M$, the construction repeats over
fixed, evenly spaced within-head coordinates. Both steps operate across
query-head streams while preserving the native channel order inside every head.

Having expanded the admissible grouping scope, we next organize heads by
saliency. For attention output $y^{\mathrm{pre}\text{-}o}_{l,t}$, let
$W^l_{o,:,(k,h,d)}$ be the corresponding output-projection column. We assign
each complete query head the aggregate weighted saliency
\begin{equation}
 \eta_l(k,h)=\sum_d\mathbb{E}_t\!\left[
 \left|y^{\mathrm{pre}\text{-}o}_{l,t}(k,h,d)\right|
 \left\lVert W^l_{o,:,(k,h,d)}\right\rVert_2\right],
 \label{eq:oproj-head-saliency}
\end{equation}
where the expectation is over calibration tokens. Head order then places
salient and less-salient query heads at complementary positions, increasing
saliency separation within local groups without changing within-head channel
order.

HGA is realized as a static permutation of the completed attention output, with
the corresponding input columns of $W_o$ reordered accordingly. This preserves
attention semantics and the dense mapping while remaining compatible with
regular \nm{} execution, without a separate global relayout.

Table~\ref{tab:oproj-scope} reflects this progression: Cross-head provides the
main deployable gain, Cross-KV reduces error further, and saliency-based Head
order improves the final layout. The complete design approaches, and in output
fidelity surpasses, the unrestricted Global SGA diagnostic, showing that a
regular head-level layout recovers most benefits of unconstrained permutation.

\begin{table*}[!t]
\centering
\small
\setlength{\tabcolsep}{3.3pt}
\begin{tabular*}{\textwidth}{@{\extracolsep{\fill}}lc*{12}{c}@{}}
\toprule
\multicolumn{2}{c}{} & \multicolumn{3}{c}{Llama-3-8B-Inst} & \multicolumn{3}{c}{Qwen2.5-7B-Inst} & \multicolumn{3}{c}{Qwen2.5-14B-Inst} & \multicolumn{3}{c}{Qwen3-30B-A3B} \\
\cmidrule(lr){3-5}\cmidrule(lr){6-8}\cmidrule(lr){9-11}\cmidrule(lr){12-14}
Method & \nm{} & 0-shot & 5-shot & PPL$\downarrow$ & 0-shot & 5-shot & PPL$\downarrow$ & 0-shot & 5-shot & PPL$\downarrow$ & 0-shot & 5-shot & PPL$\downarrow$ \\
\midrule
Dense & -- & 66.16 & 56.95 & 8.24 & 66.81 & 77.38 & 7.38 & 70.49 & 82.08 & 5.63 & 66.09 & 80.94 & 8.73 \\
\midrule
Raw & \multirow{4}{*}{2:4} & 53.66 & \runnerup{34.25} & 17.17 & 58.97 & 56.10 & 11.51 & 63.76 & 63.77 & 9.16 & 60.34 & \runnerup{68.30} & 11.35 \\
Wanda & & \runnerup{54.32} & 33.40 & 16.83 & 59.39 & \runnerup{56.18} & \runnerup{11.44} & 63.72 & 63.52 & 9.18 & 60.27 & 67.49 & \runnerup{11.09} \\
Amber-Pruner$^{*}$ & & 54.03 & 34.20 & \runnerup{16.62} & \runnerup{59.98} & 56.09 & 11.48 & \runnerup{64.02} & \runnerup{64.30} & \runnerup{9.11} & \runnerup{60.45} & 68.13 & 11.11 \\
S-GAP & & \best{56.63} & \best{37.74} & \best{14.73} & \best{61.97} & \best{62.69} & \best{10.22} & \best{65.17} & \best{69.02} & \best{8.37} & \best{63.24} & \best{70.47} & \best{10.53} \\
\midrule
Raw & \multirow{4}{*}{4:8} & 57.98 & 39.47 & 12.35 & 61.97 & 64.32 & 9.51 & \runnerup{66.26} & 70.76 & 7.85 & 62.00 & 71.71 & 10.34 \\
Wanda & & 58.24 & \runnerup{40.10} & \runnerup{12.11} & \runnerup{62.06} & \runnerup{64.46} & \runnerup{9.48} & 65.96 & 70.37 & \runnerup{7.84} & \runnerup{62.67} & \runnerup{71.86} & 10.18 \\
Amber-Pruner$^{*}$ & & \runnerup{58.47} & 39.58 & 12.11 & 61.53 & 63.85 & 9.48 & 65.97 & \runnerup{71.02} & 7.84 & 62.12 & 71.33 & \runnerup{10.18} \\
S-GAP & & \best{59.96} & \best{42.60} & \best{11.41} & \best{63.34} & \best{67.07} & \best{9.06} & \best{67.56} & \best{73.28} & \best{7.54} & \best{64.22} & \best{73.08} & \best{9.90} \\
\midrule
Raw & \multirow{4}{*}{8:16} & 59.55 & 42.73 & 11.10 & 63.16 & 67.25 & 8.90 & \runnerup{66.97} & 73.04 & \runnerup{7.39} & 63.08 & \runnerup{74.06} & 9.92 \\
Wanda & & 60.03 & \runnerup{43.29} & \runnerup{10.94} & \runnerup{63.23} & \runnerup{67.59} & \runnerup{8.87} & 66.50 & 73.41 & 7.39 & \runnerup{63.60} & 73.61 & \runnerup{9.83} \\
Amber-Pruner$^{*}$ & & \runnerup{60.13} & 42.91 & 10.96 & 63.10 & 66.95 & 8.89 & 66.69 & \runnerup{73.91} & 7.39 & 62.81 & 73.36 & 9.83 \\
S-GAP & & \best{61.09} & \best{45.06} & \best{10.50} & \best{63.68} & \best{68.66} & \best{8.63} & \best{67.27} & \best{74.95} & \best{7.19} & \best{64.52} & \best{74.40} & \best{9.58} \\
\bottomrule
\end{tabular*}
\caption{Main quality results. Accuracy (\%) reports unweighted seven-task
zero-shot and three-task five-shot averages; PPL uses WikiText2. Bold
and underline mark the best and second-best sparse results.
$^{*}$Amber-Pruner uses the same four sparse sites as the other methods.}
\label{tab:main-shot}
\end{table*}

\begin{table*}[!t]
\centering
\small
\begin{tabular*}{\textwidth}{@{\extracolsep{\fill}}lc*{8}{c}@{}}
\toprule
\multicolumn{2}{c}{} & \multicolumn{2}{c}{Llama-3-8B-Inst} & \multicolumn{2}{c}{Qwen2.5-7B-Inst} & \multicolumn{2}{c}{Qwen2.5-14B-Inst} & \multicolumn{2}{c}{Qwen3-30B-A3B} \\
\cmidrule(lr){3-4}\cmidrule(lr){5-6}\cmidrule(lr){7-8}\cmidrule(lr){9-10}
Method & \nm{} & GSM8K & LongBench & GSM8K & LongBench & GSM8K & LongBench & GSM8K & LongBench \\
\midrule
Dense & -- & 75.96 & -- & 87.95 & 57.05 & 91.05 & 60.80 & 91.36 & 56.22 \\
\midrule
Raw & \multirow{4}{*}{2:4} & 42.76 & -- & \runnerup{71.65} & 46.80 & \runnerup{85.37} & 50.46 & 87.57 & \runnerup{51.62} \\
Wanda & & 41.85 & -- & 66.57 & 47.72 & 83.40 & \runnerup{51.44} & \runnerup{88.93} & 51.18 \\
Amber-Pruner$^{*}$ & & \runnerup{42.99} & -- & 69.52 & \runnerup{48.56} & 83.24 & 50.85 & \best{89.01} & 50.74 \\
S-GAP & & \best{49.13} & -- & \best{72.25} & \best{52.09} & \best{87.19} & \best{53.09} & \runnerup{88.93} & \best{51.76} \\
\midrule
Raw & \multirow{4}{*}{4:8} & 54.06 & -- & \best{79.98} & \runnerup{51.69} & \runnerup{88.70} & \best{55.43} & 89.61 & \runnerup{51.98} \\
Wanda & & 55.27 & -- & \runnerup{77.03} & 50.50 & \best{88.93} & \runnerup{55.35} & 89.54 & 51.59 \\
Amber-Pruner$^{*}$ & & \runnerup{55.57} & -- & \runnerup{77.03} & 51.55 & 88.10 & 54.10 & \runnerup{89.99} & 51.74 \\
S-GAP & & \best{59.51} & -- & 74.98 & \best{53.30} & 88.63 & 55.03 & \best{90.75} & \best{53.66} \\
\midrule
Raw & \multirow{4}{*}{8:16} & \runnerup{61.87} & -- & \best{80.14} & 53.30 & 89.76 & \runnerup{55.78} & 89.31 & 52.77 \\
Wanda & & 61.64 & -- & 77.63 & \runnerup{53.34} & 89.01 & \runnerup{55.78} & 89.84 & 52.74 \\
Amber-Pruner$^{*}$ & & 59.14 & -- & 75.13 & 52.63 & \runnerup{89.92} & 55.58 & \best{90.14} & \runnerup{53.11} \\
S-GAP & & \best{64.22} & -- & \runnerup{78.09} & \best{53.72} & \best{90.37} & \best{56.63} & \runnerup{89.92} & \best{54.16} \\
\bottomrule
\end{tabular*}
\caption{Generation and long-context accuracy (\%). LongBench averages five
subsets; Llama-3 results are omitted because the evaluated prompts exceed the
checkpoint's supported context length. $^{*}$Amber-Pruner uses matched sparse
sites.}
\label{tab:generation}
\end{table*}

\noindent\textbf{QKV-Coupled Saliency Scoring (QCS).}\label{sec:qkv-qcs}
HGA resolves the output-side head/KV topology, but the shared QKV input has a
different scoring imbalance. In GQA, the Q projection has
$g_q=n_q/n_{kv}$ times as many output rows as K or V. The raw score used by SGA,
$s^{\mathrm{QKV}}_{l,i}=m_{l,i}^2$, is therefore often Q-dominated and favors
routing fidelity in both permutation and Top-$N$ selection. A hidden channel,
however, affects routing and value content jointly, and its raw score does not
capture the coupled effect through RoPE~\citep{su2021roformer}, softmax, and
value aggregation.

Let $f_l^{\mathrm{attn}}$ map the shared QKV input $x_l$ to the pre-$o_{\mathrm{proj}}$
attention output $y_l^{\mathrm{pre}\text{-}o}=f_l^{\mathrm{attn}}(x_l)$. During
calibration, we use a Rademacher probe $v$~\citep{hutchinson1989stochastic} to
compute the vector--Jacobian product
$g_l=\nabla_{x_l}(v^\top y_l^{\mathrm{pre}\text{-}o})$. Since
$\mathbb{E}_v[(v^\top\delta y)^2]=\lVert\delta y\rVert_2^2$, averaging the
projected first-order effect and removing the activation energy already in
$e_{l,i}$ gives
\begin{equation}
 h_{l,i}=\frac{\mathbb{E}\!\left[(x_{l,i}g_{l,i})^2\right]}
 {e_{l,i}+\epsilon}.
 \label{eq:qcs}
\end{equation}
The expectation covers calibration samples and probes, while $\epsilon$ ensures
numerical stability. Thus, $h_{l,i}$ measures downstream-coupled sensitivity at
the $o_{\mathrm{proj}}$ input without including $W_o$ or the final output layout.

\begin{figure}[t]
\centering
\includegraphics[width=\columnwidth]{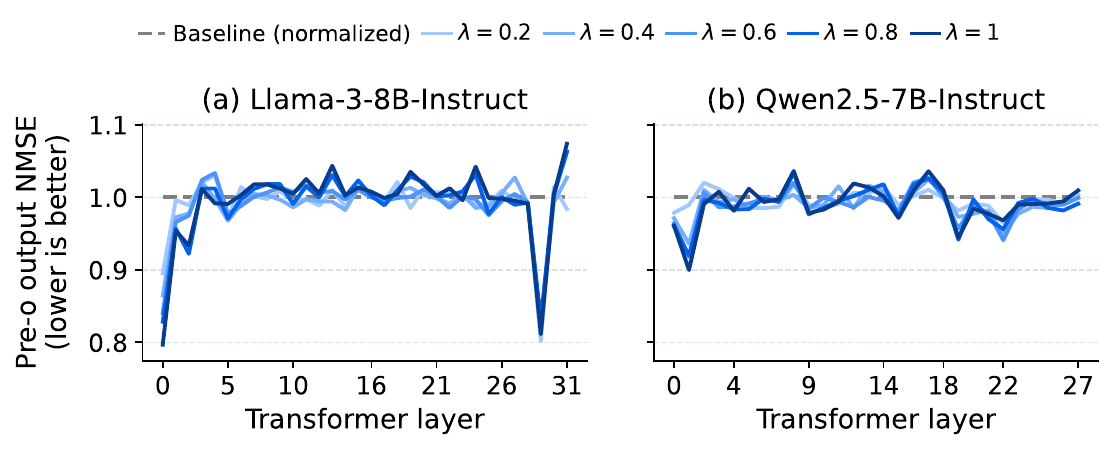}
\caption{Layer-adaptive QKV score mixing. Pre-$o_{\mathrm{proj}}$ NMSE for
$\lambda\in\{0.2,0.4,0.6,0.8,1.0\}$ is normalized by each layer's
$\lambda=0$ raw saliency anchor (dashed line; lower is better). Crossings over
depth motivate selecting the mixture coefficient independently per layer.}
\label{fig:qcs-lambda}
\end{figure}

Figure~\ref{fig:qcs-lambda} shows that raw and fully downstream-coupled scores
trade places across layers, motivating a mixture rather than replacement.

After independently normalizing $s_l^{\mathrm{QKV}}$ and $h_l$ by their
layer-wise medians, denoted $\bar s_l^{\mathrm{QKV}}$ and $\bar h_l$, QCS forms
\begin{equation}
 s^{\mathrm{QCS}}_{l,i}=(1-\lambda_l)\bar s_{l,i}^{\mathrm{QKV}}
 +\lambda_l\bar h_{l,i}.
 \label{eq:qcs-mix}
\end{equation}
The effective weight factor $m^{\mathrm{QCS}}_{l,i}=\sqrt{s^{\mathrm{QCS}}_{l,i}}$
replaces $m_{l,i}$ in QKV grouping and online selection. On a disjoint selector
block, each layer selects $\lambda_l$ from $\{0,0.1,\ldots,1\}$ to minimize
pre-$o_{\mathrm{proj}}$ NMSE, retaining the raw score when downstream coupling
offers no local benefit.
Sensitivity estimation and coefficient selection use disjoint subsets of the
ARC training split, with eight probes per fitting sequence and no evaluation
data used for fitting or selection. Appendix~\ref{app:qcs} gives the
calibration block sizes and selection details.

\subsection{Dynamic 2:4 Prefill Kernel}

CUTLASS~\citep{nvidia2026cutlass} natively accelerates 2:4 sparse GEMM using Sparse Tensor Cores and
consumes a precompressed sparse operand and its
metadata, an interface commonly used with static weight masks. We extend this
path to token-dependent activation sparsity with a runtime CUDA preparation
stage. For every token and contiguous four-channel group, our operator applies
the weighted score in Equation~\ref{eq:gap-online}, retains the top two
activations, and emits CUTLASS-compatible compressed values and metadata for
the ensuing sparse GEMM. This dynamic 2:4 path enables the measured LLM
prefill acceleration reported in Table~\ref{tab:prefill4090}, whose timing
includes both selection and packing overhead.

\section{Experiments}

\subsection{Setup}

We evaluate Meta-Llama-3-8B-Instruct~\citep{grattafiori2024llama},
Qwen2.5-7B/14B-Instruct~\citep{qwen2025qwen25technicalreport}, and
Qwen3-30B-A3B~\citep{yang2025qwen3}. The three dense models use complete
S-GAP; Qwen3 uses the same SGA/HGA/QCS pipeline with a dense router and
MoE-specific layouts. Sparsity is applied only during prefill; decoding remains dense.
Unless otherwise specified, calibration uses 64K tokens from the ARC
training split~\citep{clark2018think}, disjoint from all evaluation data. MoE
gate/up layouts are shared per layer, while down layouts are expert-specific
(Appendix~\ref{app:moe}).

We compare \emph{Raw}, contiguous magnitude top-$N$-of-$M$;
\emph{Wanda}~\citep{sun2024simple}, adapted to activation sparsity through
consumer-column weighting; \emph{Amber-Pruner}$^{*}$~\citep{an2025amber}, evaluated
at the same sparse sites; and S-GAP. Dense is the unsparsified reference, while
matched unstructured selection is diagnostic only. We evaluate 2:4, 4:8, and
8:16 at 50\% sparsity; the latter two test larger groups but are not
CUTLASS-native sparse formats. We benchmark only 2:4 with our CUTLASS-based
kernel. Accuracy averages seven zero-shot~\citep{clark2018think,zellers2019hellaswag,clark2019boolq,mihaylov2018can,bisk2020piqa,sakaguchi2020winogrande}
and three five-shot~\citep{hendrycks2020measuring,huang2023c,li2024cmmlu}
lm-eval tasks~\citep{gao2021framework}.
We also report WikiText2 PPL~\citep{merity2016pointer}, GSM8K~\citep{cobbe2021training},
and the average over five long-context subsets from LongBench~\citep{bai2023longbench,trivedi2022musique,yang2018hotpotqa,joshi2017triviaqa}.
Full settings and per-task results appear in Appendices~\ref{app:settings}
and~\ref{app:results}.

\subsection{Main Quality Results}

Table~\ref{tab:main-shot} reports prompt-group accuracy and WikiText2 PPL for
four models and three \nm{} formats. S-GAP is best among sparse methods in all
24 accuracy and 12 PPL cells, with average gains over the strongest competing
sparse result in each setting of 1.38 points on zero-shot and 2.48 points on
five-shot tasks. The advantage persists from 2:4 to 4:8 and 8:16.
Table~\ref{tab:generation} further shows competitive GSM8K and stable
LongBench results. This cross-task consistency suggests a layout-level benefit
that is not tied to a particular prompt family. These gains extend beyond
multiple-choice tasks to generative and long-context workloads.

\subsection{Ablation Studies}

Unless stated otherwise, all ablations use matched 2:4 activation sparsity and
report seven-task zero-shot average accuracy; each table varies only the stated
factor.

\begin{table}[!t]
\centering
\small
\setlength{\tabcolsep}{2.0pt}
\begin{tabular}{@{}lccccc@{}}
\toprule
Model & Raw & + W-score & + SGA & + HGA & + QCS \\
\midrule
Llama-3-8B-Inst & 53.66 & 54.34 & 55.02 & 56.50 & \best{56.63} \\
Qwen2.5-7B-Inst & 58.97 & 59.46 & 60.34 & 61.12 & \best{61.97} \\
\bottomrule
\end{tabular}
\caption{Progressive ablation. W-score weights token selection by consumer-column
norms without permutation; SGA, HGA, and QCS are then added cumulatively.}
\label{tab:progressive-components}
\end{table}

\noindent\textbf{Progressive components.}
Table~\ref{tab:progressive-components} separates the two decisions introduced
at the SGA stage. Weight-aware selection improves Raw by 0.68 and 0.49 points
on Llama-3 and Qwen2.5; with the score fixed, SGA adds another 0.68 and 0.88
points, isolating the contribution of grouping. HGA and QCS provide
complementary attention gains: HGA contributes more on Llama-3, whereas QCS is
slightly larger on Qwen2.5. Together, the components improve both models by
about three points.

\begin{table}[!t]
\centering
\small
\setlength{\tabcolsep}{4.0pt}
\begin{tabular}{@{}lccc@{}}
\toprule
Model & $\lambda=0$ & $\lambda=1$ & Adaptive mix \\
\midrule
Llama-3-8B-Inst & 56.50 & 56.54 & \best{56.63} \\
Qwen2.5-7B-Inst & 61.12 & 61.25 & \best{61.97} \\
\bottomrule
\end{tabular}
\caption{QCS score mixing. Endpoints use raw consumer-weight scores
($\lambda=0$) or downstream-coupled sensitivity ($\lambda=1$); Adaptive mix
calibrates $\lambda$ per layer.}
\label{tab:qcs-policy-ablation}
\end{table}

\noindent\textbf{Layer-adaptive QCS mixing.}
Table~\ref{tab:qcs-policy-ablation} shows that adapting the mixture to each
layer outperforms both fixed endpoints by up to 0.72 points. Together with the
depth-dependent crossings in Figure~\ref{fig:qcs-lambda}, this confirms that
their relative utility varies by layer.

\begin{table}[!t]
\centering
\small
\setlength{\tabcolsep}{7.0pt}
\begin{tabular}{@{}lcc@{}}
\toprule
Model & Legal random & S-GAP \\
\midrule
Llama-3-8B-Inst & 54.67 & \best{56.63} \\
Qwen2.5-7B-Inst & 59.58 & \best{61.97} \\
\bottomrule
\end{tabular}
\caption{Permutation ablation. Legal random respects attention topology;
S-GAP groups channels by saliency.}
\label{tab:random-permutation-ablation}
\end{table}

\noindent\textbf{Saliency-guided permutation.}
Table~\ref{tab:random-permutation-ablation} shows that replacing S-GAP's
saliency-stratified layout with a topology-legal random one loses 1.96 and 2.40
points. Permutation alone is therefore insufficient; saliency-stratified
grouping is decisive.

\noindent\textbf{Activation-only versus weight-aware scoring.}
Table~\ref{tab:score-source-ablation} shows that weight-aware scores, including
QCS at QKV, improve activation-only scoring by 0.25 and 0.69 points. Activation
magnitude alone misses consumer sensitivity.

\noindent\textbf{Calibration robustness.}
Across calibration sources and token budgets, Table~\ref{tab:calibration-ablation}
limits accuracy and PPL variation to 0.23 and 0.17, respectively, demonstrating
robustness to the evaluated calibration configurations.

\begin{table}[!t]
\centering
\small
\setlength{\tabcolsep}{7.0pt}
\begin{tabular}{@{}lcc@{}}
\toprule
Model & Activation-only & Weight-aware \\
\midrule
Llama-3-8B-Inst & 56.38 & \best{56.63} \\
Qwen2.5-7B-Inst & 61.28 & \best{61.97} \\
\bottomrule
\end{tabular}
\caption{Score-source ablation with matched S-GAP layouts. Weight-aware
scoring includes QCS.}
\label{tab:score-source-ablation}
\end{table}

\begin{table}[!t]
\centering
\small
\setlength{\tabcolsep}{5.0pt}
\begin{tabular}{@{}lccc@{}}
\toprule
Calibration & Tokens & 0-shot & PPL$\downarrow$ \\
\midrule
ARC & 32K & 56.64 & 14.69 \\
ARC (default) & 64K & 56.63 & 14.73 \\
ARC & 128K & 56.55 & 14.74 \\
WikiText2 & 64K & 56.78 & 14.57 \\
\bottomrule
\end{tabular}
\caption{Llama-3-8B-Inst. calibration robustness: seven-task accuracy (\%) and
WikiText2 PPL. Default: 64K ARC.}
\label{tab:calibration-ablation}
\end{table}

\begin{table}[!t]
\centering
\small
\begin{tabular*}{\columnwidth}{@{\extracolsep{\fill}}ccccc@{}}
\toprule
& \multicolumn{2}{c}{ARC-E} & \multicolumn{2}{c}{WinoGrande} \\
\cmidrule(lr){2-3}\cmidrule(lr){4-5}
Batch & Dense & S-GAP & Dense & S-GAP \\
\midrule
16 & 29.49 & \best{20.44 (1.44$\times$)} & 6.92 & \best{4.78 (1.45$\times$)} \\
\addlinespace[2pt]
32 & 26.89 & \best{17.70 (1.52$\times$)} & 5.81 & \best{4.09 (1.42$\times$)} \\
\addlinespace[2pt]
48 & 26.48 & \best{16.93 (1.56$\times$)} & 5.59 & \best{3.62 (1.54$\times$)} \\
\addlinespace[2pt]
64 & 26.26 & \best{16.62 (1.58$\times$)} & 5.44 & \best{3.50 (1.56$\times$)} \\
\bottomrule
\end{tabular*}
\caption{Qwen2.5-7B-Instruct prefill latency (s) on RTX 4090, including dynamic
selection, packing, and sparse execution. Parentheses give speedup over dense.}
\label{tab:prefill4090}
\end{table}

\subsection{Dynamic 2:4 Prefill Efficiency}

We benchmark our CUTLASS-based Dynamic 2:4 Prefill Kernel for
Qwen2.5-7B-Instruct in BF16 on an RTX 4090. CUDA events time the complete
model forward with the original lm-eval ordering and padding, including
fixed-layout handling, selection, packing, and sparse GEMMs. Data loading,
tokenization, and offline weight packing are excluded. Across the evaluated
tasks and batch sizes 16--64,
Table~\ref{tab:prefill4090} reports $1.42$--$1.58\times$ speedup over dense
execution, showing that dynamic mask preparation remains compatible with
practical 2:4 prefill acceleration.

\section{Conclusion}

Efficient \nm{} activation sparsity depends not only on which channels each
token retains, but also on which channels share each local budget. S-GAP makes
this grouping decision explicit: SGA aligns local competitors with channel
saliency, while HGA and QCS adapt the layout and score to attention topology
and QKV coupling. Across three dense models, one MoE model, and three \nm{}
formats, S-GAP ranks first among sparse methods in every main-table accuracy
and perplexity setting, with competitive generation and long-context results.
Its dynamic 2:4 path further achieves $1.42$--$1.58\times$ measured
model-forward prefill speedup on Qwen2.5-7B-Instruct, retaining its quality
gains over matched 2:4 baselines under regular, hardware-accelerated execution.

\FloatBarrier
\section*{Acknowledgments}

This work is supported by the National Science and Technology Major Special
Project (No. 2026ZD0130601), the National Key R\&D Program of China
(No. 2026YFE0101200), the National Natural Science Foundation of China
(No. 62671175), and the Shanghai General AI Foundation Models Program
(No. 2025SHZDZX026D38). The computations in this research were performed
using the CFFF platform of Fudan University.

\bibliography{citation_bib}

\clearpage
\appendix
\twocolumn[{\centering\fontsize{16}{20}\selectfont\bfseries Appendix\par\medskip}]
\raggedbottom
\makeatletter
\setlength{\@fptop}{0pt}
\setlength{\@fpsep}{16pt}
\setlength{\@fpbot}{0pt plus1fil}
\setlength{\@dblfptop}{0pt}
\setlength{\@dblfpsep}{16pt}
\setlength{\@dblfpbot}{0pt plus1fil}
\makeatother
\setcounter{table}{0}
\setcounter{figure}{0}
\setcounter{equation}{0}
\setcounter{algorithm}{0}
\renewcommand{\thetable}{S\arabic{table}}
\renewcommand{\thefigure}{S\arabic{figure}}
\renewcommand{\theequation}{S\arabic{equation}}
\renewcommand{\thealgorithm}{S\arabic{algorithm}}
\setcounter{secnumdepth}{2}
\begingroup
\small
\setlength{\tabcolsep}{0pt}
\renewcommand{\arraystretch}{1.04}
\noindent\begin{tabular}{@{}p{1.2em}p{2.4em}p{\dimexpr\columnwidth-3.6em\relax}@{}}
\textbf{A} & \multicolumn{2}{l}{\textbf{Experimental Settings}} \\
& A.1 & Models and Sparse Configurations \\
& A.2 & Calibration \\
& A.3 & Evaluation Tasks and Metrics \\
& A.4 & LongBench as a Long-Prefill Evaluation \\
& A.5 & Baselines and Reference Roles \\[2pt]
\textbf{B} & \multicolumn{2}{l}{\textbf{MoE Adaptation}} \\
& B.1 & Dense Router \\
& B.2 & Shared Gate/Up Layout \\
& B.3 & Expert-Specific Down Layout \\[2pt]
\textbf{C} & \multicolumn{2}{l}{\textbf{QCS Calibration and Layer-Adaptive Mixing}} \\[2pt]
\textbf{D} & \multicolumn{2}{l}{\textbf{Algorithms}} \\
& D.1 & S-GAP Calibration and Prefill \\
& D.2 & Factorized Head--Group Alignment \\
& D.3 & QKV-Coupled Saliency Scoring \\[2pt]
\textbf{E} & \multicolumn{2}{l}{\textbf{Component Ablation across \nm{} Formats}} \\[2pt]
\textbf{F} & \multicolumn{2}{l}{\textbf{Complete Per-Task Results}} \\[2pt]
\textbf{G} & \multicolumn{2}{l}{\textbf{Deployment Realization and Dynamic 2:4 Kernel}} \\
& G.1 & Absorbing Static Permutations \\
& G.2 & Hardware-Compatible $o_{\mathrm{proj}}$ Layout \\
& G.3 & Dynamic 2:4 Kernel \\
& G.4 & Current Limitations
\end{tabular}
\endgroup

This supplement details the evaluation protocol, architecture-specific
implementation, layer-wise QCS policies, algorithms, per-task results, and
deployment.

\section{Experimental Settings}
\label{app:settings}

\subsection{Models and Sparse Configurations}

We evaluate three dense grouped-query-attention (GQA) models and one routed
mixture-of-experts (MoE) model: Llama-3-8B-Instruct~\citep{grattafiori2024llama},
Qwen2.5-7B/14B-Instruct~\citep{qwen2025qwen25technicalreport}, and
Qwen3-30B-A3B~\citep{yang2025qwen3}. \method{} sparsifies the shared QKV
input, gate/up input, input to $o_{\mathrm{proj}}$, and down-projection input
during prefill; decoding remains dense.

We evaluate 2:4, 4:8, and 8:16 at 50\% sparsity. The latter two settings test
larger local group widths but are not sparse formats natively supported by the
evaluated CUTLASS path; hardware acceleration is therefore reported only for
2:4.
Table~\ref{tab:model-config} summarizes the shared sparse inputs and the
MoE-specific MLP layouts.

\begin{table*}[t]
\centering
\caption{Evaluated architectures and component scopes. All models sparsify the
same four projection inputs; only the MoE MLP layout is architecture-specific.}
\label{tab:model-config}
\small
\begin{tabular*}{\textwidth}{@{\extracolsep{\fill}}llll@{}}
\toprule
Model & Architecture & Sparse inputs & \method{} components \\
\midrule
Llama-3-8B-Instruct & Dense GQA & QKV, gate/up, $o_{\mathrm{proj}}$, down inputs & SGA + HGA + QCS \\
Qwen2.5-7B-Instruct & Dense GQA & QKV, gate/up, $o_{\mathrm{proj}}$, down inputs & SGA + HGA + QCS \\
Qwen2.5-14B-Instruct & Dense GQA & QKV, gate/up, $o_{\mathrm{proj}}$, down inputs & SGA + HGA + QCS \\
Qwen3-30B-A3B & Routed MoE with GQA & Same four inputs & SGA + HGA + QCS; MoE MLP layouts \\
\bottomrule
\end{tabular*}
\end{table*}

\subsection{Calibration}

Unless otherwise specified, SGA channel statistics use
$32\times2{,}048=65{,}536$ tokens from the ARC training
split~\citep{clark2018think}. The QCS fitting and selector blocks are additional
non-overlapping ARC-training blocks listed in Table~\ref{tab:calibration-config}.
ARC training and evaluation splits are disjoint, and none of the calibration
blocks contains evaluation examples.

Table~\ref{tab:calibration-config} lists the calibration sizes and the disjoint
QCS fitting and selection blocks.

\begin{table*}[t]
\centering
\caption{Default calibration configuration. QCS sensitivity estimation and
coefficient selection use disjoint ARC-training blocks.}
\label{tab:calibration-config}
\small
\begin{tabular*}{\textwidth}{@{\extracolsep{\fill}}llrrl@{}}
\toprule
Component & Source & Samples & Length & Additional setting \\
\midrule
SGA channel statistics & ARC train & 32 & 2,048 & 65,536 tokens total \\
QCS sensitivity, compact view & ARC train & 24 & 256 & 8 probes \\
QCS sensitivity, full-MC view & ARC train & 24 & 256 & 8 probes \\
QCS selector & Disjoint ARC train block & 12 & 1,024 & Layer-wise pre-$o_{\mathrm{proj}}$ NMSE \\
\bottomrule
\end{tabular*}
\end{table*}

\begin{table*}[t]
\begin{minipage}[t]{0.485\textwidth}
\centering
\captionof{table}{Selected LongBench subsets. Reserving 32 generation tokens
permits up to 32,736 prefill tokens under the 32,768-token context budget.}
\label{tab:longbench-config}
\small
\setlength{\tabcolsep}{4.5pt}
\begin{tabular}{@{}lrr@{}}
\toprule
Subset & Avg. input words & Max. generation \\
\midrule
MuSiQue & 11,214 & 32 tokens \\
PassageCount & 11,141 & 32 tokens \\
PassageRetrieval-en & 9,289 & 32 tokens \\
HotpotQA & 9,151 & 32 tokens \\
TriviaQA & 8,209 & 32 tokens \\
\bottomrule
\end{tabular}
\end{minipage}\hfill
\begin{minipage}[t]{0.485\textwidth}
\centering
\captionof{table}{MoE layout and scoring scope. The router remains dense;
only the down layout is expert-specific.}
\label{tab:moe-layout}
\small
\setlength{\tabcolsep}{3.5pt}
\begin{tabular}{@{}lll@{}}
\toprule
Component & Layout scope & Reason \\
\midrule
Router & Dense & Preserve routing \\
QKV input & Per-layer layout + QCS & Shared attention path \\
$o_{\mathrm{proj}}$ input & Per-layer HGA & Shared attention path \\
Gate/up input & Shared per layer & Shared routed input \\
Down input & Per layer and expert & Expert-specific activation \\
\bottomrule
\end{tabular}
\end{minipage}
\end{table*}

\begin{table*}[t]
\centering
\caption{Layer-wise QCS policies under 2:4 sparsity. ``Improved'' counts layers
whose selected mixture lowers selector-block NMSE relative to $\lambda=0$;
``Interior'' denotes $0<\lambda_l<1$. Reduction is the mean relative NMSE
decrease over all layers.}
\label{tab:qcs-summary}
\small
\begin{tabular*}{\textwidth}{@{\extracolsep{\fill}}lrrrrrrr@{}}
\toprule
Model & Layers & Improved & $\lambda=0$ & Interior & $\lambda=1$ &
Mean/median $\lambda$ & Mean NMSE reduction \\
\midrule
Llama-3-8B-Instruct & 32 & 28 & 4 & 24 & 4 & 0.55 / 0.55 & 2.39\% \\
Qwen2.5-7B-Instruct & 28 & 27 & 1 & 23 & 4 & 0.57 / 0.70 & 2.35\% \\
Qwen2.5-14B-Instruct & 48 & 32 & 16 & 28 & 4 & 0.38 / 0.25 & 1.37\% \\
Qwen3-30B-A3B & 48 & 48 & 0 & 32 & 16 & 0.77 / 0.90 & 3.65\% \\
\midrule
\textbf{Total} & \textbf{156} & \textbf{135} & \textbf{21} &
\textbf{107} & \textbf{28} & -- & -- \\
\bottomrule
\end{tabular*}
\end{table*}

\begin{figure*}[t]
\centering
\includegraphics[width=\textwidth,height=0.45\textheight]{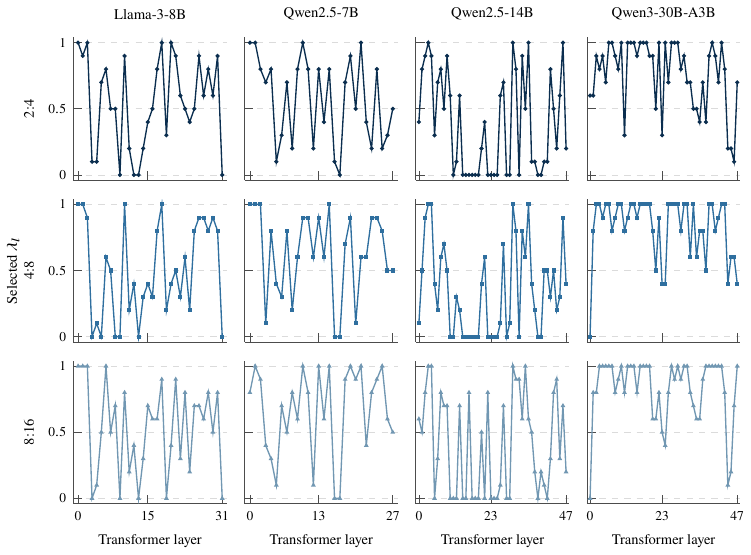}
\caption{Layer-wise QCS mixing coefficients across \nm{} formats.
Rows correspond to 2:4, 4:8, and 8:16; columns correspond to
models. The preferred mixture varies with depth, architecture, and group
width. Layer indices are zero-based.}
\label{fig:qcs-lambdas}
\end{figure*}

For the 2:4 policies detailed in Appendix~\ref{app:qcs}, each layer selects
$\lambda_l\in\{0,0.1,\ldots,1\}$ by minimizing $o_{\mathrm{proj}}$-input NMSE
on the selector block rather than a task loss. Larger groups use the same
held-out criterion with format-specific policies.

\subsection{Evaluation Tasks and Metrics}

Evaluation uses lm-eval-harness~\citep{gao2021framework}. The seven zero-shot
tasks are ARC-Easy, ARC-Challenge, HellaSwag, BoolQ, OpenBookQA, PIQA, and
WinoGrande~\citep{clark2018think,zellers2019hellaswag,clark2019boolq,mihaylov2018can,bisk2020piqa,sakaguchi2020winogrande}.
The three five-shot tasks are MMLU, CEval, and
CMMLU~\citep{hendrycks2020measuring,huang2023c,li2024cmmlu}. We report ordinary
accuracy and the unweighted mean within each prompt group. WikiText2
perplexity (PPL)~\citep{merity2016pointer} is reported separately and never
enters an accuracy average; GSM8K is reported separately as a
generation-oriented math accuracy task and does not enter either prompt-group
average. LongBench~\citep{bai2023longbench} uses its official
task metrics and their unweighted mean over five selected subsets, with sparse
prefill followed by dense generation.

The tasks target the following capabilities:
\begin{itemize}
\setlength{\itemsep}{0.15em}
\item \textbf{ARC-Easy}: elementary science question answering with relatively direct reasoning.
\item \textbf{ARC-Challenge}: more difficult science questions requiring multi-step reasoning.
\item \textbf{HellaSwag}: commonsense scenario completion and plausible continuation selection.
\item \textbf{BoolQ}: yes/no reading comprehension grounded in a given passage.
\item \textbf{OpenBookQA}: elementary science reasoning that combines a core fact with the question context.
\item \textbf{PIQA}: physical commonsense reasoning about how everyday goals can be achieved.
\item \textbf{WinoGrande}: commonsense pronoun resolution and coreference disambiguation.
\item \textbf{MMLU}: broad academic and professional knowledge across multiple subjects.
\item \textbf{CEval}: Chinese exam-style knowledge across multiple disciplines.
\item \textbf{CMMLU}: Chinese language, cultural, and subject knowledge evaluation.
\item \textbf{GSM8K}: multi-step grade-school mathematical word-problem solving.
\item \textbf{WikiText2}: next-token language-modeling quality, measured by perplexity.
\end{itemize}

Per-task accuracies are reported as percentages. Averages use unrounded values
and can therefore differ by 0.01 from the mean of the displayed cells. These
tasks use the lm-eval prompt renderings without chat wrapping.

\subsection{LongBench as a Long-Prefill Evaluation}

To test long prefill, we use five long-input LongBench subsets under a 32,768-token
context budget and reserve 32 tokens for generation, allowing up to 32,736
prefill tokens. MuSiQue, HotpotQA, and TriviaQA originate
from~\citet{trivedi2022musique}, \citet{yang2018hotpotqa}, and
\citet{joshi2017triviaqa}.

As Table~\ref{tab:longbench-config} shows, every selected subset averages more
than 8K input words and therefore directly stresses long prefill.

The five LongBench subsets probe complementary long-context behaviors:
\begin{itemize}
\setlength{\itemsep}{0.15em}
\item \textbf{MuSiQue}: compositional multi-hop question answering over dispersed evidence.
\item \textbf{PassageCount}: counting or aggregation over information distributed in a long passage.
\item \textbf{PassageRetrieval-en}: locating the relevant evidence span in an English long context.
\item \textbf{HotpotQA}: multi-hop reasoning that requires combining evidence from multiple sources.
\item \textbf{TriviaQA}: open-domain fact retrieval and answer extraction from long contexts.
\end{itemize}

We use direct-answer prompts, greedy decoding, and batch size 1. Thinking is
disabled for Qwen3, and TriviaQA omits chat wrapping. Overlength inputs are
truncated from the left. Llama-3 results are omitted because the evaluated
prompts exceed the checkpoint's supported context length.

\subsection{Baselines and Reference Roles}

Dense is the unsparsified reference; matched-sparsity unstructured selection is
a structural diagnostic, not a speed baseline. The regular \nm{} baselines are Raw,
Wanda~\citep{sun2024simple}, and Amber-Pruner~\citep{an2025amber}. Raw uses
magnitude-only local top-$N$ selection, while Wanda weights activations by
consumer-column norms. Amber-Pruner$^{*}$ uses the same four sparse sites; its
original layer-skipping strategy changes the compute budget and is not directly
comparable in these tables.

\section{MoE Adaptation}
\label{app:moe}

\subsection{Dense Router}

For Qwen3-30B-A3B, the router input and router computation remain dense. This
preserves the routing decision and adds no \method{} selection or packing to
the relatively narrow hidden-to-expert projection.

\subsection{Shared Gate/Up Layout}

Let hidden state $x$ be routed to expert $e$, whose gate and up activations are
\begin{equation}
g_e=W_{g,e}x,\qquad u_e=W_{u,e}x.
\end{equation}
Because $x$ is shared by every selected expert, we calibrate one gate/up SGA
permutation $P$ per layer from the shared hidden-state statistics. Its consumer
factor aggregates the expert bank,
\begin{equation}
m_i^2=\sum_e\left(\lVert W_{g,e,:,i}\rVert_2^2+
                       \lVert W_{u,e,:,i}\rVert_2^2\right).
\end{equation}
The same input permutation is absorbed into every expert:
\begin{equation}
x'=Px,\qquad W'_{r,e}=W_{r,e}P^\top,\quad r\in\{g,u\}.
\end{equation}
Thus $W'_{r,e}x'=W_{r,e}x$ for $r\in\{g,u\}$ and every expert. A
separate gate/up permutation per expert would require separately reordering and
packing the same routed input for each selected expert, duplicating runtime
work. The implemented gate/up grouping is therefore shared across experts.

\subsection{Expert-Specific Down Layout}

The down-projection input
\begin{equation}
z_e=\operatorname{SiLU}(g_e)\odot u_e
\end{equation}
is expert-specific because each expert has independent gate/up weights and
receives a different routed token distribution. We collect $z_e$ statistics
separately and construct one down permutation $R_e$ per expert. It is exactly
absorbable because SiLU and multiplication are elementwise:
\begin{equation}
\operatorname{SiLU}(R_eg_e)\odot R_eu_e=R_ez_e.
\end{equation}
Combining $R_e$ with the shared gate/up input layout $P$ gives
\begin{equation}
\begin{aligned}
W'_{g,e}&=R_eW_{g,e}P^\top, &
W'_{u,e}&=R_eW_{u,e}P^\top,\\
W'_{d,e}&=W_{d,e}R_e^\top .
\end{aligned}
\end{equation}
The composed transform preserves $W_{d,e}z_e$, so each expert can use an
independent intermediate layout. Only the down input uses a per-expert
permutation; the gate/up input layout remains shared. The router stays dense,
while SGA, HGA, and QCS on the attention path are unchanged.

Table~\ref{tab:moe-layout} consolidates these scopes: routing remains dense,
attention layouts are shared per layer, and expert specialization is confined
to the down-projection input where the activation itself is expert-specific.

\section{QCS Calibration and Layer-Adaptive Mixing}
\label{app:qcs}

Let $s^{\mathrm{QKV}}_{l,i}=m_{l,i}^{2}$ denote the raw consumer-weight score
at the shared QKV input, and let $h_{l,i}$ denote the downstream-coupled
sensitivity measured at the attention output immediately before
$o_{\mathrm{proj}}$. QCS combines their scale-aligned forms as
\begin{equation}
s^{\mathrm{QCS}}_{l,i}=(1-\lambda_l)\bar{s}^{\mathrm{QKV}}_{l,i}
+\lambda_l\bar{h}_{l,i},
\label{eq:qcs-supp}
\end{equation}
where each bar denotes independent normalization by the corresponding
layer-wise median, matching the score definition in the main paper.

We estimate $h_{l,i}$ from two ARC-training views: compact question--answer
strings and full multiple-choice prompts. Each uses 24 sequences of length 256
and eight Rademacher probes~\citep{hutchinson1989stochastic}. Their observations
are aggregated across prompts, probes, and views. A disjoint block of 12
sequences of length 1,024 selects $\lambda_l\in\{0,0.1,\ldots,1\}$ by
$o_{\mathrm{proj}}$-input NMSE, with ties resolved toward the smaller
coefficient. The probe generation and legal-random permutation control use the
default random-generator settings of the evaluation scripts; no
benchmark-specific seed is set, and no seed sweep or seed-based selection is
performed.

The selected score drives both QKV decisions: offline grouping ranks channels
by $e_{l,i}s^{\mathrm{QCS}}_{l,i}$, while token-wise selection uses
$|x_{l,t,i}|\sqrt{s^{\mathrm{QCS}}_{l,i}}$. All probing and coefficient
selection are completed during calibration.

Table~\ref{tab:qcs-summary} summarizes the selected 2:4 policies. QCS improves
the raw-score anchor in 135 of 156 layers, while 107 layers choose an interior
coefficient, showing that the raw and downstream-coupled scores are generally
complementary rather than interchangeable. Figure~\ref{fig:qcs-lambdas}
further shows that the preferred mixture varies with depth, architecture, and
\nm{} group width.

\section{Algorithms}
\label{app:algorithms}

\subsection{S-GAP Calibration and Prefill}

Algorithm~\ref{alg:sgap} summarizes the pipeline: QCS scores QKV, HGA lays out
$o_{\mathrm{proj}}$, and SGA handles the other sites under the MoE scopes in
Appendix~\ref{app:moe}. Calibration fixes layouts and multipliers; only local
top-$N$ selection varies by token.

\begin{algorithm*}[!t]
\caption{S-GAP calibration and deployment}
\label{alg:sgap}
\fontsize{9}{10.25}\selectfont
\begin{algorithmic}[1]
\Require Model, calibration set, \nm{} pattern, and channel width $D$
\Ensure Static layouts, multipliers, and packed weights
\For{each layer $l$ and sparse site $s$}
    \State Collect energy $e_{l,s,i}$ and consumer factor $m_{l,s,i}$
    \If{$s$ is the shared QKV input}
        \State $(s^{\mathrm{QCS}},\lambda_l)\gets\Call{QCS}{l,e,m^2,\mathcal{C}_{\mathrm{fit}},\mathcal{C}_{\mathrm{sel}}}$
        \State $(a_i,w_i)\gets(e_i s^{\mathrm{QCS}}_i,\sqrt{s^{\mathrm{QCS}}_i})$
    \Else
        \State $(a_i,w_i)\gets(e_i m_i^2,m_i)$
    \EndIf
    \If{$s$ is the input to $o_{\mathrm{proj}}$}
        \State $\pi\gets\Call{HGA}{l,y^{\mathrm{pre}\text{-}o},W_o,M}$
    \Else
        \State $\rho\gets\Call{StableDescendingRank}{a}$; $Q\gets D/M$
        \State $\pi(kM+j)\gets\rho(k+jQ)$ for $k\in[0,Q)$, $j\in[0,M)$
    \EndIf
    \State Verify and absorb $\pi$; store $w$ in $\pi$ order
\EndFor
\For{each prefill token and contiguous $M$-channel group}
    \State Keep top $N$ by $|x_i|w_i$; pack values and metadata
\EndFor
\end{algorithmic}
\end{algorithm*}

\subsection{Factorized Head--Group Alignment}

Algorithm~\ref{alg:hga} realizes Head-local--Cross-head--Cross-KV by aligning
the same within-head coordinates, ranking heads by saliency, and reversing
alternating orders. The layout covers all $n_qd_h$ coordinates exactly once
without head-internal shifts.
The construction assumes GQA divisibility ($n_{kv}\mid n_q$) and the
corresponding divisibility of $M$ and $d_h$ shown in Algorithm~\ref{alg:hga};
all evaluated configurations satisfy them.

\begin{algorithm*}[!t]
\caption{Factorized Head--Group Alignment (HGA)}
\label{alg:hga}
\fontsize{9}{10.25}\selectfont
\begin{algorithmic}[1]
\Require $n_q,n_{kv},d_h,M$, calibration output $y^{\mathrm{pre}\text{-}o}$, and $W_o$
\Ensure Static permutation $\phi$ over $o_{\mathrm{proj}}$ input
\State Verify $n_q\bmod n_{kv}=0$ and either $M\mid n_{kv}$ or $n_{kv}\mid M$
\State $g_q\gets n_q/n_{kv}$; $\Call{Index}{k,p,d}\gets(k g_q+p)d_h+d$
\For{each KV-sharing group $k$ and query-head slot $p$}
    \State $\eta(k,p)\gets\sum_d\mathbb{E}_t[|y^{\mathrm{pre}\text{-}o}_t(k,p,d)|\lVert W_{o,:,\Call{Index}{k,p,d}}\rVert_2]$
\EndFor
\State $\mathcal{B}\gets$ consecutive $M$-KV blocks if $M\le n_{kv}$; otherwise $\{[0,n_{kv})\}$
\For{each $B=(k_0,\ldots,k_{|B|-1})\in\mathcal{B}$ and position $j$}
    \State $\rho\gets\Call{StableDescendingRank}{\eta(k_j,:)}$
    \State $\sigma_{k_j}\gets\rho$ if $j$ is even, else $\Call{Reverse}{\rho}$
\EndFor
\State $\mathcal{T}\gets[\ ]$ \Comment{Ordered list of $M$-channel groups}
\If{$M\le n_{kv}$}
    \State Verify $M\mid d_h$
    \For{$B=(k_0,\ldots,k_{M-1})$, $d_0\in\{0,M,\ldots,d_h-M\}$, $p$, and $r$}
        \State Append $[\Call{Index}{k_j,\sigma_{k_j}(p),d_0+r}\ \textbf{for}\ j\in[0,M)]$ to $\mathcal{T}$
        \Statex \hspace{\algorithmicindent}$p\in[0,g_q),\ r\in[0,M)$
    \EndFor
\Else
    \State $c\gets M/n_{kv}$; $b\gets d_h/c$; verify $c\mid d_h$
    \For{$p$ and $d_0\in[0,b)$}
        \State Append $[\Call{Index}{k_j,\sigma_{k_j}(p),d_0+r b}\ \textbf{for}\ j,r]$ to $\mathcal{T}$
        \Statex \hspace{\algorithmicindent}$j\in[0,n_{kv}),\ r\in[0,c)$
    \EndFor
\EndIf
\State $\phi\gets\Call{Concatenate}{\mathcal{T}}$; verify bijective; \Return $\phi$
\end{algorithmic}
\end{algorithm*}

\subsection{QKV-Coupled Saliency Scoring}

Algorithm~\ref{alg:qcs} details downstream-sensitivity estimation and mixture
selection during calibration. The resulting score is fixed for deployment.

\begin{algorithm*}[!t]
\caption{QKV-Coupled Saliency Scoring (QCS) calibration}
\label{alg:qcs}
\fontsize{9}{10.25}\selectfont
\begin{algorithmic}[1]
\Require Layer $l$, energy $e$, raw score $s^{\mathrm{QKV}}=m^2$, and blocks $\mathcal{C}_{\mathrm{fit}},\mathcal{C}_{\mathrm{sel}}$
\Require $\Lambda=\{0,0.1,\ldots,1\}$
\Ensure QCS score $s^{\mathrm{QCS}}$ and coefficient $\lambda_l$
\For{$\text{view}\in\{\text{compact},\text{full-MC}\}$}
    \State Take 24 ARC-training sequences of length 256
    \For{each of eight Rademacher probes $v$}
        \State $y\gets$ attention output at the $o_{\mathrm{proj}}$ input
        \State $g\gets\nabla_x\langle v,y\rangle$ with respect to the shared QKV input
        \State Record $(x\odot g)^2/(e+\epsilon)$
    \EndFor
\EndFor
\State $h\gets$ channel-wise mean over prompts, views, and probes
    \State Apply independent layer-wise median normalization to $s^{\mathrm{QKV}}$ and $h$
\For{$\lambda\in\Lambda$}
    \State $s_\lambda\gets(1-\lambda)\bar{s}^{\mathrm{QKV}}+\lambda\bar{h}$
    \State Build groups from $e\odot s_\lambda$
    \State Select locally with $|x|\odot\sqrt{s_\lambda}$
    \State $E_\lambda\gets$ $o_{\mathrm{proj}}$-input NMSE on $\mathcal{C}_{\mathrm{sel}}$
\EndFor
\State $\lambda_l\gets\arg\min_{\lambda\in\Lambda}(E_\lambda,\lambda)$
\State \Return $s_{\lambda_l},\lambda_l$
\end{algorithmic}
\end{algorithm*}

\section{Component Ablation across \nm{} Formats}
\label{app:cross-format-ablation}

Together with the 2:4 ablation in the main paper, Table~\ref{tab:progressive-components-wide}
extends the component analysis to 4:8 and tests whether each contribution
persists as the \nm{} group width grows. W-score adds consumer-weight-aware
selection to Raw without channel permutation, followed cumulatively by SGA,
HGA, and QCS.

\begin{table}[H]
\centering
\caption{Progressive 4:8 ablation. Entries are seven-task zero-shot average
accuracy (\%); components are added cumulatively from left to right.}
\label{tab:progressive-components-wide}
\small
\setlength{\tabcolsep}{2.0pt}
\begin{tabular}{@{}lccccc@{}}
\toprule
Model & Raw & + W-score & + SGA & + HGA & + QCS \\
\midrule
Llama-3-8B-Inst & 57.98 & 58.27 & 58.55 & 59.49 & \best{59.96} \\
Qwen2.5-7B-Inst & 61.97 & 62.07 & 62.52 & 63.27 & \best{63.34} \\
\bottomrule
\end{tabular}
\end{table}

Every component improves accuracy in both the main-paper 2:4 ablation and the
4:8 extension. HGA contributes the largest 4:8 increment on both models,
showing that attention-specific alignment remains useful as group width
changes. The complete pipeline improves Raw by 1.98 points on Llama-3 and 1.37
on Qwen2.5; the smaller totals than at 2:4 are consistent with wider groups
easing local competition. QCS remains beneficial, although its incremental
gain is model dependent.

\section{Complete Per-Task Results}
\label{app:results}

Tables~\ref{tab:llama-full}--\ref{tab:qwen3-full} report per-task
\texttt{acc}, means from unrounded task values, and WikiText2 PPL; the asterisk
denotes Amber-Pruner at matched sparse inputs. \method{} leads all 24
prompt-group averages and all 12 PPL settings among sparse methods, with gains
distributed across tasks rather than concentrated in one benchmark.
GSM8K is fully reported in the main paper's generation table and is kept
separate because it evaluates generated multi-step arithmetic rather than
prompt-scored answer selection.
Across Tables~\ref{tab:longbench-qwen7}--\ref{tab:longbench-qwen3}, \method{}
leads in eight of nine settings. The only exception is Qwen2.5-14B at 4:8,
where it trails Raw by 0.40 points. Llama-3 is omitted because these inputs
exceed its supported context.

\begin{table*}[t]
\centering
\caption{Per-task accuracy (\%) and WikiText2 PPL for Llama-3-8B-Instruct.}
\label{tab:llama-full}
\scriptsize
\setlength{\tabcolsep}{2.2pt}
\resizebox{\textwidth}{!}{%
\begin{tabular}{@{}llrrrrrrrrrrrrr@{}}
\toprule
\multirow{2}{*}{Method} & \multirow{2}{*}{\nm{}} &
\multicolumn{7}{c}{Zero-shot tasks} & \multicolumn{3}{c}{Five-shot tasks} &
\multicolumn{2}{c}{Average} & \multirow{2}{*}{PPL$\downarrow$} \\
\cmidrule(lr){3-9}\cmidrule(lr){10-12}\cmidrule(lr){13-14}
& & ARC-E & ARC-C & Hella. & BoolQ & OBQA & PIQA & Wino. & MMLU & CEval & CMMLU & 0-shot & 5-shot & \\
\midrule
Dense & -- & 82.28 & 53.50 & 57.99 & 84.53 & 35.40 & 78.02 & 71.43 & 64.58 & 52.75 & 53.51 & 66.16 & 56.95 & 8.24 \\
\midrule
Raw & 2:4 & 69.65 & 36.35 & 44.04 & 71.53 & 22.60 & 70.67 & 60.77 & 41.48 & 31.65 & 29.63 & 53.66 & 34.25 & 17.17 \\
Wanda & 2:4 & 69.28 & 36.52 & 44.25 & 72.32 & 25.40 & 72.47 & 59.98 & 40.52 & 29.12 & 30.56 & 54.32 & 33.40 & 16.83 \\
Amber-Pruner$^*$ & 2:4 & 69.32 & 35.24 & 44.33 & 71.87 & 23.40 & 72.25 & 61.80 & 41.11 & 31.05 & 30.44 & 54.03 & 34.20 & 16.62 \\
\method{} & 2:4 & 71.63 & 39.08 & 46.23 & 75.93 & 27.60 & 72.25 & 63.69 & 45.60 & 34.47 & 33.16 & \best{56.63} & \best{37.74} & \best{14.73} \\
\midrule
Raw & 4:8 & 73.48 & 40.19 & 48.71 & 76.97 & 28.00 & 73.72 & 64.80 & 48.93 & 34.47 & 35.00 & 57.98 & 39.47 & 12.35 \\
Wanda & 4:8 & 73.57 & 40.53 & 48.64 & 77.92 & 28.00 & 74.48 & 64.56 & 49.36 & 36.26 & 34.67 & 58.24 & 40.10 & 12.11 \\
Amber-Pruner$^*$ & 4:8 & 73.36 & 40.61 & 48.89 & 77.83 & 29.00 & 74.43 & 65.19 & 49.15 & 34.10 & 35.49 & 58.47 & 39.58 & 12.11 \\
\method{} & 4:8 & 74.92 & 43.69 & 50.01 & 80.31 & 30.80 & 74.32 & 65.67 & 52.07 & 38.34 & 37.40 & \best{59.96} & \best{42.60} & \best{11.41} \\
\midrule
Raw & 8:16 & 74.96 & 42.83 & 50.51 & 80.12 & 29.40 & 74.65 & 64.40 & 52.98 & 37.82 & 37.39 & 59.55 & 42.73 & 11.10 \\
Wanda & 8:16 & 75.21 & 42.92 & 50.74 & 79.82 & 30.60 & 75.35 & 65.59 & 52.73 & 38.48 & 38.65 & 60.03 & 43.29 & 10.94 \\
Amber-Pruner$^*$ & 8:16 & 74.58 & 42.66 & 50.93 & 79.97 & 31.40 & 74.37 & 67.01 & 52.55 & 37.37 & 38.80 & 60.13 & 42.91 & 10.96 \\
\method{} & 8:16 & 75.38 & 45.65 & 51.42 & 80.70 & 31.20 & 74.27 & 68.98 & 54.66 & 39.75 & 40.78 & \best{61.09} & \best{45.06} & \best{10.50} \\
\bottomrule
\end{tabular}}
\end{table*}

\begin{table*}[t]
\centering
\caption{Per-task accuracy (\%) and WikiText2 PPL for Qwen2.5-7B-Instruct.}
\label{tab:qwen7-full}
\scriptsize
\setlength{\tabcolsep}{2.2pt}
\resizebox{\textwidth}{!}{%
\begin{tabular}{@{}llrrrrrrrrrrrrr@{}}
\toprule
\multirow{2}{*}{Method} & \multirow{2}{*}{\nm{}} &
\multicolumn{7}{c}{Zero-shot tasks} & \multicolumn{3}{c}{Five-shot tasks} &
\multicolumn{2}{c}{Average} & \multirow{2}{*}{PPL$\downarrow$} \\
\cmidrule(lr){3-9}\cmidrule(lr){10-12}\cmidrule(lr){13-14}
& & ARC-E & ARC-C & Hella. & BoolQ & OBQA & PIQA & Wino. & MMLU & CEval & CMMLU & 0-shot & 5-shot & \\
\midrule
Dense & -- & 81.86 & 52.65 & 61.96 & 86.39 & 34.40 & 79.54 & 70.88 & 71.77 & 80.16 & 80.21 & 66.81 & 77.38 & 7.38 \\
\midrule
Raw & 2:4 & 74.07 & 43.34 & 50.17 & 81.87 & 27.20 & 72.85 & 63.30 & 58.65 & 54.31 & 55.35 & 58.97 & 56.10 & 11.51 \\
Wanda & 2:4 & 73.91 & 42.66 & 49.90 & 82.94 & 29.00 & 73.50 & 63.85 & 57.78 & 55.50 & 55.28 & 59.39 & 56.18 & 11.44 \\
Amber-Pruner$^*$ & 2:4 & 72.90 & 44.20 & 50.17 & 82.81 & 30.40 & 73.18 & 66.22 & 58.00 & 54.83 & 55.43 & 59.98 & 56.09 & 11.48 \\
\method{} & 2:4 & 75.72 & 47.01 & 52.17 & 84.10 & 32.00 & 74.54 & 68.27 & 61.94 & 63.37 & 62.75 & \best{61.97} & \best{62.69} & \best{10.22} \\
\midrule
Raw & 4:8 & 75.17 & 47.53 & 53.57 & 84.83 & 31.00 & 75.57 & 66.14 & 63.14 & 64.86 & 64.95 & 61.97 & 64.32 & 9.51 \\
Wanda & 4:8 & 75.72 & 47.53 & 53.67 & 84.56 & 32.00 & 76.28 & 64.64 & 63.66 & 64.41 & 65.30 & 62.06 & 64.46 & 9.48 \\
Amber-Pruner$^*$ & 4:8 & 76.52 & 46.59 & 53.70 & 84.65 & 29.00 & 75.19 & 65.04 & 62.76 & 64.56 & 64.23 & 61.53 & 63.85 & 9.48 \\
\method{} & 4:8 & 77.40 & 49.57 & 55.16 & 84.62 & 31.80 & 77.20 & 67.64 & 65.22 & 67.68 & 68.30 & \best{63.34} & \best{67.07} & \best{9.06} \\
\midrule
Raw & 8:16 & 78.32 & 49.91 & 55.38 & 84.53 & 31.60 & 76.06 & 66.30 & 64.98 & 68.05 & 68.73 & 63.16 & 67.25 & 8.90 \\
Wanda & 8:16 & 77.99 & 48.21 & 55.25 & 84.86 & 33.20 & 75.35 & 67.72 & 65.08 & 69.91 & 67.79 & 63.23 & 67.59 & 8.87 \\
Amber-Pruner$^*$ & 8:16 & 77.36 & 47.61 & 55.62 & 85.23 & 32.20 & 76.12 & 67.56 & 64.78 & 67.24 & 68.84 & 63.10 & 66.95 & 8.89 \\
\method{} & 8:16 & 77.95 & 50.43 & 56.36 & 85.57 & 32.40 & 76.55 & 66.54 & 66.15 & 68.87 & 70.97 & \best{63.68} & \best{68.66} & \best{8.63} \\
\bottomrule
\end{tabular}}
\end{table*}

\begin{table*}[t]
\centering
\caption{Per-task accuracy (\%) and WikiText2 PPL for Qwen2.5-14B-Instruct.}
\label{tab:qwen14-full}
\scriptsize
\setlength{\tabcolsep}{2.2pt}
\resizebox{\textwidth}{!}{%
\begin{tabular}{@{}llrrrrrrrrrrrrr@{}}
\toprule
\multirow{2}{*}{Method} & \multirow{2}{*}{\nm{}} &
\multicolumn{7}{c}{Zero-shot tasks} & \multicolumn{3}{c}{Five-shot tasks} &
\multicolumn{2}{c}{Average} & \multirow{2}{*}{PPL$\downarrow$} \\
\cmidrule(lr){3-9}\cmidrule(lr){10-12}\cmidrule(lr){13-14}
& & ARC-E & ARC-C & Hella. & BoolQ & OBQA & PIQA & Wino. & MMLU & CEval & CMMLU & 0-shot & 5-shot & \\
\midrule
Dense & -- & 85.73 & 60.32 & 65.62 & 87.98 & 36.40 & 81.66 & 75.69 & 78.87 & 83.66 & 83.72 & 70.49 & 82.08 & 5.63 \\
\midrule
Raw & 2:4 & 78.66 & 49.23 & 53.64 & 87.77 & 30.80 & 77.64 & 68.59 & 64.21 & 63.22 & 63.88 & 63.76 & 63.77 & 9.16 \\
Wanda & 2:4 & 78.75 & 50.17 & 53.82 & 86.88 & 31.20 & 76.55 & 68.67 & 64.36 & 63.15 & 63.05 & 63.72 & 63.52 & 9.18 \\
Amber-Pruner$^*$ & 2:4 & 79.76 & 50.51 & 53.88 & 87.03 & 32.80 & 76.66 & 67.48 & 64.45 & 64.26 & 64.20 & 64.02 & 64.30 & 9.11 \\
\method{} & 2:4 & 81.02 & 50.60 & 55.62 & 87.22 & 33.40 & 77.53 & 70.80 & 68.06 & 69.47 & 69.54 & \best{65.17} & \best{69.02} & \best{8.37} \\
\midrule
Raw & 4:8 & 82.20 & 54.27 & 57.27 & 87.80 & 33.80 & 77.48 & 71.03 & 69.31 & 71.62 & 71.35 & 66.26 & 70.76 & 7.85 \\
Wanda & 4:8 & 80.77 & 53.07 & 57.18 & 88.38 & 33.60 & 77.97 & 70.72 & 69.26 & 70.80 & 71.05 & 65.96 & 70.37 & 7.84 \\
Amber-Pruner$^*$ & 4:8 & 80.72 & 52.90 & 57.44 & 88.26 & 33.60 & 78.24 & 70.64 & 69.45 & 72.51 & 71.11 & 65.97 & 71.02 & 7.84 \\
\method{} & 4:8 & 83.00 & 54.18 & 58.44 & 88.53 & 37.00 & 79.38 & 72.38 & 71.24 & 74.52 & 74.07 & \best{67.56} & \best{73.28} & \best{7.54} \\
\midrule
Raw & 8:16 & 82.07 & 55.97 & 59.00 & 87.58 & 34.00 & 78.67 & 71.51 & 71.31 & 73.92 & 73.88 & 66.97 & 73.04 & 7.39 \\
Wanda & 8:16 & 81.57 & 54.78 & 58.77 & 88.23 & 31.80 & 78.56 & 71.82 & 71.32 & 74.96 & 73.96 & 66.50 & 73.41 & 7.39 \\
Amber-Pruner$^*$ & 8:16 & 82.32 & 54.69 & 59.22 & 88.41 & 34.60 & 77.42 & 70.17 & 71.57 & 76.15 & 74.00 & 66.69 & 73.91 & 7.39 \\
\method{} & 8:16 & 82.03 & 54.86 & 59.94 & 88.44 & 34.20 & 78.73 & 72.69 & 72.62 & 76.45 & 75.79 & \best{67.27} & \best{74.95} & \best{7.19} \\
\bottomrule
\end{tabular}}
\end{table*}

\begin{table*}[t]
\centering
\caption{Per-task accuracy (\%) and WikiText2 PPL for Qwen3-30B-A3B.}
\label{tab:qwen3-full}
\scriptsize
\setlength{\tabcolsep}{2.2pt}
\resizebox{\textwidth}{!}{%
\begin{tabular}{@{}llrrrrrrrrrrrrr@{}}
\toprule
\multirow{2}{*}{Method} & \multirow{2}{*}{\nm{}} &
\multicolumn{7}{c}{Zero-shot tasks} & \multicolumn{3}{c}{Five-shot tasks} &
\multicolumn{2}{c}{Average} & \multirow{2}{*}{PPL$\downarrow$} \\
\cmidrule(lr){3-9}\cmidrule(lr){10-12}\cmidrule(lr){13-14}
& & ARC-E & ARC-C & Hella. & BoolQ & OBQA & PIQA & Wino. & MMLU & CEval & CMMLU & 0-shot & 5-shot & \\
\midrule
Dense & -- & 78.83 & 52.82 & 59.59 & 88.56 & 34.00 & 79.43 & 69.38 & 77.84 & 84.18 & 80.80 & 66.09 & 80.94 & 8.73 \\
\midrule
Raw & 2:4 & 74.49 & 45.05 & 50.93 & 83.76 & 27.80 & 75.57 & 64.80 & 66.92 & 69.84 & 68.14 & 60.34 & 68.30 & 11.35 \\
Wanda & 2:4 & 73.36 & 44.37 & 51.00 & 83.52 & 30.00 & 75.14 & 64.48 & 66.72 & 68.65 & 67.10 & 60.27 & 67.49 & 11.09 \\
Amber-Pruner$^*$ & 2:4 & 72.94 & 44.20 & 50.93 & 84.37 & 30.40 & 75.35 & 64.96 & 67.52 & 69.76 & 67.10 & 60.45 & 68.13 & 11.11 \\
\method{} & 2:4 & 78.79 & 51.79 & 52.37 & 86.12 & 31.40 & 76.28 & 65.90 & 70.13 & 72.36 & 68.93 & \best{63.24} & \best{70.47} & \best{10.53} \\
\midrule
Raw & 4:8 & 75.67 & 47.87 & 53.48 & 85.54 & 30.80 & 75.90 & 64.72 & 70.77 & 72.66 & 71.71 & 62.00 & 71.71 & 10.34 \\
Wanda & 4:8 & 75.38 & 47.70 & 53.35 & 85.23 & 32.20 & 76.88 & 67.96 & 70.41 & 73.70 & 71.48 & 62.67 & 71.86 & 10.18 \\
Amber-Pruner$^*$ & 4:8 & 76.43 & 48.04 & 53.57 & 85.66 & 29.20 & 76.28 & 65.67 & 70.18 & 72.44 & 71.37 & 62.12 & 71.33 & 10.18 \\
\method{} & 4:8 & 79.46 & 52.47 & 54.30 & 86.36 & 32.20 & 77.20 & 67.56 & 72.23 & 75.56 & 71.45 & \best{64.22} & \best{73.08} & \best{9.90} \\
\midrule
Raw & 8:16 & 77.48 & 48.98 & 54.49 & 85.96 & 32.00 & 76.44 & 66.22 & 72.33 & 76.08 & 73.78 & 63.08 & 74.06 & 9.92 \\
Wanda & 8:16 & 77.74 & 49.40 & 54.38 & 86.02 & 33.20 & 76.55 & 67.88 & 72.20 & 75.11 & 73.51 & 63.60 & 73.61 & 9.83 \\
Amber-Pruner$^*$ & 8:16 & 76.68 & 48.63 & 54.48 & 85.41 & 30.80 & 77.09 & 66.61 & 72.08 & 74.74 & 73.27 & 62.81 & 73.36 & 9.83 \\
\method{} & 8:16 & 79.88 & 53.07 & 55.15 & 86.85 & 32.00 & 77.58 & 67.09 & 73.48 & 77.34 & 72.39 & \best{64.52} & \best{74.40} & \best{9.58} \\
\bottomrule
\end{tabular}}
\end{table*}

\begin{table*}[t]
\centering
\caption{LongBench results for Qwen2.5-7B-Instruct. Each subset uses its
official metric; Avg is the unweighted mean.}
\label{tab:longbench-qwen7}
\small
\begin{tabular*}{\textwidth}{@{\extracolsep{\fill}}llrrrrrr@{}}
\toprule
Method & \nm{} & MuSiQue & Pass.Count & Pass.Retr.-en & HotpotQA & TriviaQA & Avg \\
\midrule
Dense & -- & 30.65 & 10.50 & 98.00 & 56.91 & 89.19 & 57.05 \\
\midrule
Raw & 2:4 & 18.94 & 3.00 & 90.00 & 38.91 & 83.13 & 46.80 \\
Wanda & 2:4 & 19.53 & 3.00 & 92.00 & 39.97 & 84.11 & 47.72 \\
Amber-Pruner$^*$ & 2:4 & 21.43 & 4.50 & 90.50 & 42.07 & 84.30 & 48.56 \\
\method{} & 2:4 & 24.28 & 4.50 & 95.50 & 49.20 & 86.96 & \best{52.09} \\
\midrule
Raw & 4:8 & 23.56 & 2.00 & 96.50 & 50.22 & 86.18 & 51.69 \\
Wanda & 4:8 & 22.44 & 1.50 & 96.50 & 46.62 & 85.44 & 50.50 \\
Amber-Pruner$^*$ & 4:8 & 24.39 & 2.50 & 96.50 & 48.75 & 85.62 & 51.55 \\
\method{} & 4:8 & 27.04 & 1.50 & 98.50 & 53.03 & 86.45 & \best{53.30} \\
\midrule
Raw & 8:16 & 26.71 & 2.50 & 97.00 & 52.12 & 88.18 & 53.30 \\
Wanda & 8:16 & 28.52 & 3.50 & 96.00 & 51.46 & 87.22 & 53.34 \\
Amber-Pruner$^*$ & 8:16 & 25.61 & 2.50 & 99.50 & 50.22 & 85.31 & 52.63 \\
\method{} & 8:16 & 25.10 & 1.50 & 98.50 & 53.21 & 90.29 & \best{53.72} \\
\bottomrule
\end{tabular*}
\end{table*}

\begin{table*}[t]
\centering
\caption{LongBench results for Qwen2.5-14B-Instruct. Each subset uses its
official metric; Avg is the unweighted mean.}
\label{tab:longbench-qwen14}
\small
\begin{tabular*}{\textwidth}{@{\extracolsep{\fill}}llrrrrrr@{}}
\toprule
Method & \nm{} & MuSiQue & Pass.Count & Pass.Retr.-en & HotpotQA & TriviaQA & Avg \\
\midrule
Dense & -- & 39.95 & 13.50 & 99.00 & 61.35 & 90.22 & 60.80 \\
\midrule
Raw & 2:4 & 22.26 & 3.06 & 96.50 & 46.06 & 84.41 & 50.46 \\
Wanda & 2:4 & 25.62 & 4.00 & 95.50 & 46.10 & 85.99 & 51.44 \\
Amber-Pruner$^*$ & 2:4 & 21.05 & 3.00 & 97.00 & 45.94 & 87.25 & 50.85 \\
\method{} & 2:4 & 27.66 & 5.50 & 94.50 & 50.16 & 87.64 & \best{53.09} \\
\midrule
Raw & 4:8 & 29.33 & 5.50 & 99.50 & 54.05 & 88.78 & 55.43 \\
Wanda & 4:8 & 30.72 & 5.50 & 98.50 & 55.60 & 86.44 & 55.35 \\
Amber-Pruner$^*$ & 4:8 & 28.71 & 3.00 & 98.00 & 53.51 & 87.28 & 54.10 \\
\method{} & 4:8 & 32.27 & 5.50 & 96.50 & 53.83 & 87.06 & 55.03 \\
\midrule
Raw & 8:16 & 30.76 & 4.50 & 98.50 & 58.48 & 86.68 & 55.78 \\
Wanda & 8:16 & 33.06 & 4.00 & 97.50 & 56.93 & 87.42 & 55.78 \\
Amber-Pruner$^*$ & 8:16 & 31.08 & 4.00 & 98.50 & 57.59 & 86.74 & 55.58 \\
\method{} & 8:16 & 31.37 & 6.00 & 99.00 & 59.18 & 87.62 & \best{56.63} \\
\bottomrule
\end{tabular*}
\end{table*}

\begin{table*}[t]
\centering
\caption{LongBench results for Qwen3-30B-A3B. Each subset uses its official
metric; Avg is the unweighted mean.}
\label{tab:longbench-qwen3}
\small
\begin{tabular*}{\textwidth}{@{\extracolsep{\fill}}llrrrrrr@{}}
\toprule
Method & \nm{} & MuSiQue & Pass.Count & Pass.Retr.-en & HotpotQA & TriviaQA & Avg \\
\midrule
Dense & -- & 31.51 & 6.50 & 100.00 & 56.14 & 86.96 & 56.22 \\
\midrule
Raw & 2:4 & 23.27 & 4.50 & 99.00 & 44.64 & 86.71 & 51.62 \\
Wanda & 2:4 & 22.17 & 5.00 & 100.00 & 40.67 & 88.04 & 51.18 \\
Amber-Pruner$^*$ & 2:4 & 18.37 & 4.50 & 99.50 & 43.31 & 88.04 & 50.74 \\
\method{} & 2:4 & 21.64 & 3.00 & 100.00 & 45.79 & 88.37 & \best{51.76} \\
\midrule
Raw & 4:8 & 22.58 & 3.00 & 100.00 & 43.65 & 90.68 & 51.98 \\
Wanda & 4:8 & 22.23 & 2.50 & 100.00 & 43.72 & 89.51 & 51.59 \\
Amber-Pruner$^*$ & 4:8 & 21.24 & 4.50 & 100.00 & 42.34 & 90.60 & 51.74 \\
\method{} & 4:8 & 25.48 & 3.50 & 100.00 & 49.30 & 90.03 & \best{53.66} \\
\midrule
Raw & 8:16 & 21.15 & 4.00 & 100.00 & 48.54 & 90.18 & 52.77 \\
Wanda & 8:16 & 22.12 & 5.50 & 100.00 & 46.75 & 89.33 & 52.74 \\
Amber-Pruner$^*$ & 8:16 & 22.28 & 6.00 & 100.00 & 47.16 & 90.10 & 53.11 \\
\method{} & 8:16 & 24.34 & 5.50 & 100.00 & 49.10 & 91.88 & \best{54.16} \\
\bottomrule
\end{tabular*}
\end{table*}

\twocolumn[{
\begin{minipage}{\textwidth}
\centering
\small
\begin{tabular*}{\textwidth}{@{\extracolsep{\fill}}lll@{}}
\toprule
Sparse input & Static layout & Function-preserving realization \\
\midrule
QKV & One $P$ across Q, K, and V & Reorder all consumer columns and read the input in $P$ order \\
Gate/up & One $P$ across gate and up & Reorder both consumers; share $P$ across MoE experts \\
$o_{\mathrm{proj}}$ & HGA-constrained map & Write completed head outputs in target order; reorder $W_o$ columns \\
Down & One $R_e$ per layer and expert & Reorder gate/up rows and down columns with the same $R_e$ \\
\bottomrule
\end{tabular*}
\captionof{table}{Function-preserving realization of each static \method{} layout.}
\label{tab:absorption}
\end{minipage}
\medskip
}]

\section{Deployment Realization and Dynamic 2:4 Kernel}
\label{app:deployment}

\subsection{Absorbing Static Permutations}

For a static permutation matrix $P$, a linear consumer $y=Wx$ can use
\begin{equation}
x'=Px,\qquad W'=WP^\top,
\end{equation}
without changing the dense function because $W'x'=WP^\top Px=Wx$. \method{}
fixes every layout after calibration, so the corresponding relabeling can be
incorporated into adjacent weights, producer output order, or the
selector/packer read order.

Table~\ref{tab:absorption} instantiates this identity at each sparse input. All
mappings are fixed before inference and preserve the dense function; their
realizations differ only with the surrounding computation graph.

At the QKV and gate/up inputs, the selector can read the fixed layout directly
and emit the compressed sparse operand without materializing a dense gather.
The down-input layout is absorbed through paired gate/up rows and down columns,
as derived in Appendix~\ref{app:moe}.

\subsection{Hardware-Compatible $o_{\mathrm{proj}}$ Layout}

The $o_{\mathrm{proj}}$ input concatenates completed query-head outputs whose
coordinates are tied to attention-head semantics and GQA KV sharing. Arbitrary
independent channel permutations cannot generally be propagated through the
shared V projection without changing attention or requiring an irregular
full-width relayout.

HGA instead lays out complete query-head streams while preserving the semantic
identity of every within-head coordinate. Cross-head and Cross-KV determine
which channels from different query-head streams share a local budget, while
Head order pairs complementary saliency ranks. These operations change neither
the Q/K/V values used by attention nor the KV head assigned to a query head.

The resulting map is static and bijective. In an integrated implementation,
attention can write each completed head coordinate directly to its HGA
destination, where \nm{} groups are contiguous, while $W_o$ is packed with the
same column map. The access schedule is fixed and regular, preserving attention
semantics without a data-dependent gather; the prototype timing below includes
the corresponding fixed-layout handling rather than assuming it away.

\subsection{Dynamic 2:4 Kernel}

CUTLASS~\citep{nvidia2026cutlass} consumes a compressed 2:4 operand and its
metadata. We add a CUDA preparation stage that computes the \method{} weighted
score within every contiguous four-channel group, retains two activations per
token, and emits CUTLASS-compatible values and metadata for the subsequent
sparse GEMM.

The main-paper measurements use Qwen2.5-7B-Instruct in BF16 on an RTX 4090,
with PyTorch 2.9.1+cu128, Transformers 4.57.3, lm-eval 0.4.12, and SDPA
attention. We compare the implemented \method{} sparse model against the paired
unsparsified PyTorch model path, since the reported number is intended to
measure the deployable end-to-end effect of applying dynamic 2:4 at the four
sparse inputs. The sparse path uses the corresponding \method{} operators,
including fused QKV and MLP variants where available. For every task, batch
size, and backend, two length-64 warm-up forwards precede evaluation. CUDA
events then time every top-level model forward in the full lm-eval request
stream, including the prototype's layout handling, weighted selection,
compression, metadata generation, and sparse GEMMs. Calibration, offline
weight packing, data loading, tokenization, and harness preparation are outside
the timed interval.

We preserve lm-eval request ordering, padding, and final partial batches and
report the sum of all timed forwards from one complete request-stream pass per
configuration. Across batch sizes 16--64, ARC-Easy has median input length
26--26.5 tokens and 90th-percentile length 52--52.5; WinoGrande has median
length 20 and 90th-percentile length 26.1--26.8. Before timing, we verify tensor
shapes and compare kernel outputs with a PyTorch reference under identical
layouts and masks. This protocol produces the $1.42$--$1.58\times$ speedups
reported in the main paper.

\begin{table}[H]
\centering
\caption{Backend fidelity sweep on Qwen2.5-7B-Instruct with identical layouts
and masks. Speedup is relative to the unsparsified dense forward; ARC-E/C use
\texttt{acc\_norm} and WinoGrande uses \texttt{acc}.}
\label{tab:kernel-fidelity}
\small
\setlength{\tabcolsep}{2.8pt}
\begin{tabular}{@{}clrrr@{}}
\toprule
\multirow{2}{*}{Batch} & \multirow{2}{*}{Task} &
\multicolumn{2}{c}{Accuracy (\%)} & \multirow{2}{*}{Speedup} \\
\cmidrule(lr){3-4}
& & Masked dense & Sparse kernel & \\
\midrule
\multirow{3}{*}{32}
& ARC-E & 71.84 & 71.55 & $1.49\times$ \\
& ARC-C & 48.38 & 48.72 & $1.54\times$ \\
& WinoGrande & 67.09 & 66.14 & $1.41\times$ \\
\midrule
\multirow{3}{*}{48}
& ARC-E & 72.26 & 72.14 & $1.55\times$ \\
& ARC-C & 46.33 & 48.29 & $1.57\times$ \\
& WinoGrande & 66.22 & 65.67 & $1.53\times$ \\
\midrule
\multirow{3}{*}{64}
& ARC-E & 72.05 & 71.72 & $1.60\times$ \\
& ARC-C & 49.06 & 48.38 & $1.59\times$ \\
& WinoGrande & 65.90 & 66.14 & $1.57\times$ \\
\bottomrule
\end{tabular}
\end{table}

Table~\ref{tab:kernel-fidelity} isolates the backend while holding the layouts
and masks fixed. Replacing the dense masked computation with the sparse kernel
changes the three-task mean by $-0.30$, $+0.43$, and $-0.26$ points at batch
sizes 32, 48, and 64, respectively, with no consistent direction across tasks.
The calibrated policy therefore retains its quality under the CUTLASS backend,
which delivers $1.41$--$1.60\times$ acceleration in this fidelity sweep.

\subsection{Current Limitations}

The reported latency includes the prototype's fixed-layout handling before
dynamic selection. Because every permutation is static, an integrated
implementation can fold SGA into selector reads and weight packing and HGA into
the attention write layout. Table~\ref{tab:absorption} establishes these
function-preserving realizations. We do not claim an additional speedup from
this integration path, because it is not separately benchmarked.

The measurements do not separately isolate selection, packing, sparse GEMM,
and layout costs. Hardware validation is therefore limited to the complete
dynamic 2:4 path for Qwen2.5-7B-Instruct on RTX 4090. The 4:8 and 8:16 results
evaluate quality at larger group widths; these formats are not natively
accelerated by the evaluated CUTLASS path.

\end{document}